\pdfoutput=1

\documentclass[10pt,twocolumn,letterpaper]{article}
\usepackage[pagenumbers]{cvpr}
\usepackage{booktabs,xcolor,amsmath}

\newcommand{\grp}[1]{\textit{#1}}
\newcommand{\blank}{\textcolor{gray}{\textemdash}}

\newcommand{\vii}[2]{#1\,{\scriptsize\color{black!55}#2}}

\usepackage{booktabs}   %
\usepackage{xcolor}     %
\usepackage{multirow}   %
\usepackage{fvextra}
\usepackage{graphicx}
\usepackage{pifont}     %
\usepackage{enumitem}

\usepackage{tikz}
\usetikzlibrary{arrows.meta,positioning,calc}
\usepackage{pgfplots,pgfplotstable}
\pgfplotsset{compat=1.18}
\usetikzlibrary{arrows.meta}

\usepackage{colortbl}
\definecolor{iprrow}{HTML}{E8F4EB}

\definecolor{cvprblue}{rgb}{0.21,0.49,0.74}
\usepackage[pagebackref,breaklinks,colorlinks,allcolors=cvprblue]{hyperref}
\hypersetup{pdftitle={Code-based Image Generation: Benchmarking, Baselines, and Improved Rewards}}

\def\confName{CVPR}
\def\confYear{2027}

\title{Code-based Image Generation: \\Benchmarking, Baselines, and Improved Rewards}

\author{
Nicole Wang \quad Zhanhao Liang \quad Xingjian Leng \quad Liang Zheng\\
{\normalsize Australian National University}\\[2pt]
{\tt\small \{nicole.wang, zhanhao.liang, xingjian.leng, liang.zheng\}@anu.edu.au}
}

\begin{document}
\twocolumn[{%
\renewcommand\twocolumn[1][]{#1}%
\maketitle
\begin{center}
  \includegraphics[width=\textwidth]{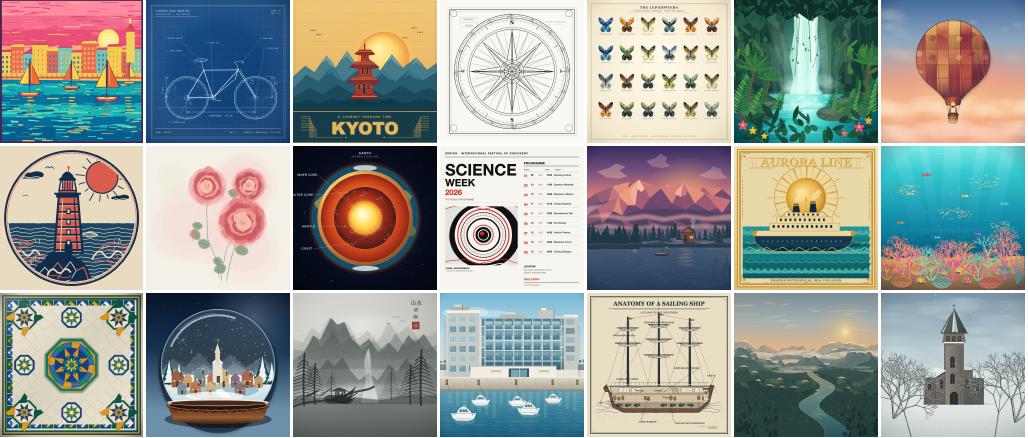}
  \captionof{figure}{Sample images from Pictor-27B, our post-trained Qwen3.8-27B model. Every image is a program. The model writes JavaScript from a text prompt, and a fixed renderer draws it. It can be read, edited and rendered at any resolution.}
  \label{fig:teaser}
\end{center}
\vspace{1em}
}]
\begin{abstract}
Recent improvements in the coding ability of language models have made code an emerging paradigm for image generation: the model writes a program, and a renderer turns it into an image. We benchmark frontier and open-weight LLMs on code-based image generation (CIG) and ask two further questions: 1) can open-source LLMs learn this capability from stronger models through post-training, and 2) does having a program enable a better reward for training? To answer them, we post-train open-source LLMs in two stages: distillation with supervised fine-tuning from a mixture of stronger teachers, then reinforcement learning with GRPO. We compare rewards that differ only by what the judge is shown: the image, the program, or both. We find that 1) after post-training, our model, Pictor-27B, matches or beats its teacher mix on GenEval2 and PRISM-Bench. 2) The program does enable a better reward: the model trained with the judge shown both image and program gains 18.0 GenEval2 GM points over its base model, against 15.5 for the program alone and 14.3 for the image alone. People also prefer its images to those of the image-only model. We analyse why. The image alone does not show what a shape is meant to be, and the program alone does not show whether it is visible in the render. Shown both, the judge can verify the intent of the program against the rendered image.

\end{abstract}
{\renewcommand{\thefootnote}{}\footnotetext{Project page: \url{https://codeimagegen.github.io}}}

\section{Introduction}
\label{sec:intro}

\begin{figure}[t]
\centering
\definecolor{imgblue}{HTML}{4D4D4D}\definecolor{progcol}{HTML}{2F5D3A}%
\def\sub{\fontsize{7}{7.8}\selectfont}%
\begin{tikzpicture}[font=\fontsize{8}{9.4}\selectfont, >={Latex[length=3.2pt,width=2.6pt]},
  t/.style={inner sep=1.5pt},
  lbl/.style={t, inner xsep=0pt, anchor=north east, align=right},
  hd/.style={t, text=black!60, anchor=base},
  rw/.style={t, inner xsep=0pt, anchor=west, align=left},
  im/.style={draw=black!45, line width=0.35pt, inner xsep=1.4pt, inner ysep=1pt, align=left, anchor=west, text width=27.6pt,
             font=\fontsize{5}{5.7}\selectfont\ttfamily},
  dec/.style={t, font=\sub, text=black, anchor=west, inner xsep=0pt, text width=47pt, align=center},
  arr/.style={->, line width=0.4pt, black!55}]
  \def\ya{0mm}\def\yc{-10.1mm}\def\al{12.1pt}\def\g{8pt}\def\ag{1.5pt}%
  \node[im, fill=black!4, text=black!70] (c1) at (\g,\ya) {-0.3\hspace*{0.6em}\hspace*{0.6em}1.1\\-0.9\hspace*{0.6em}\hspace*{0.6em}0.4\\\hspace*{0.6em}0.7\hspace*{0.6em}-0.2};
  \node[im, draw=progcol] (c3) at (\g,\yc) {cat(28);\\sun(47);\\box(3,9);};
  \node[t, text=black!60, anchor=base, inner sep=0pt, font=\sub] at ([yshift=-2.25mm]c1.south) {latent};
  \node[t, text=progcol, anchor=base, inner sep=0pt, font=\sub] at ([yshift=-2.25mm]c3.south) {program};
  \node[lbl, anchor=east] (l3) at (c3.center -| 0,0) {{\color{progcol}language model}};
  \coordinate (G) at (l3.center);
  \node[lbl, anchor=center] (l1) at (G |- c1.center) {image model};
  \node[lbl, anchor=north, inner ysep=0pt] at ([yshift=-0.3mm]l3.south) {{\sub\itshape\color{progcol}new paradigm}};
  \coordinate (D) at ([xshift=\ag+\al+\ag]c3.east);
  \node[dec] (d1) at (D |- c1) {\sub learned decoder};
  \node[dec] (d3) at (D |- c3) {\sub fixed renderer};
  \node[t, text=imgblue, anchor=west, inner xsep=0pt] (o1) at ([xshift=\ag+\al+\ag]d1.east) {image};
  \node[t, text=imgblue, anchor=west, inner xsep=0pt] (o3) at ([xshift=\ag+\al+\ag]d3.east) {image};
  \foreach \r in {1,3} {\draw[arr] ([xshift=\ag]c\r.east) -- ([xshift=-\ag]d\r.west); \draw[arr] ([xshift=\ag]d\r.east) -- ([xshift=-\ag]o\r.west);}
  \coordinate (J) at ([xshift=\g+0.9mm]o3.east);%
  \coordinate (Jc) at ([xshift=16.55pt]J);
  \newcommand{\chip}[2]{\tikz[baseline=(c.base)]\node[text=#1, inner xsep=1.4pt, inner ysep=0.8pt, text height=1.5ex, text depth=0.4ex, font=\fontsize{8}{9}\selectfont] (c) {#2};}
  \node[t, inner xsep=0pt] (r1) at (Jc |- c1) {\chip{imgblue}{image}};
  \node[t, inner xsep=0pt, align=center] (r3) at (Jc |- c3) {\chip{imgblue}{image}\\[-1.1mm]{\fontsize{5.5}{6}\selectfont\itshape\color{black!55}and/or}\\[-0.5mm]\chip{progcol}{program}};
  \def\yh{5.6mm}
  \node[hd, inner xsep=0pt] at (G |- 0,\yh) {generator};
  \node[hd] at (c3.north |- 0,\yh) {intermediate};
  \node[hd] at (d1.north |- 0,\yh) {decoder};
  \node[hd] at (o1.north |- 0,\yh) {output};
  \node[hd, inner xsep=0pt] at (Jc |- 0,\yh) {judge sees};
  \coordinate (L) at (current bounding box.west); \coordinate (R) at ([xshift=16.55pt+0.9mm]Jc);
  \fill[black, fill opacity=0.03] ([xshift=-0.9mm]J |- 0,\yh+2.6mm) rectangle (R |- 0,\yc-6.8mm);
  \draw[line width=0.5pt] (L |- 0,\yh+2.6mm) -- (R |- 0,\yh+2.6mm);
  \draw[line width=0.3pt] (L |- 0,\yh-1.3mm) -- (R |- 0,\yh-1.3mm);
  \draw[line width=0.5pt] (L |- 0,\yc-6.8mm) -- (R |- 0,\yc-6.8mm);
\end{tikzpicture}
\caption{Image generation by an image model and by an LLM. An image model maps a latent to an image with a learned decoder, so a judge sees only the image. An LLM writes a program that a fixed renderer draws, so a judge can also see the program.}
\label{fig:concept}
\end{figure}
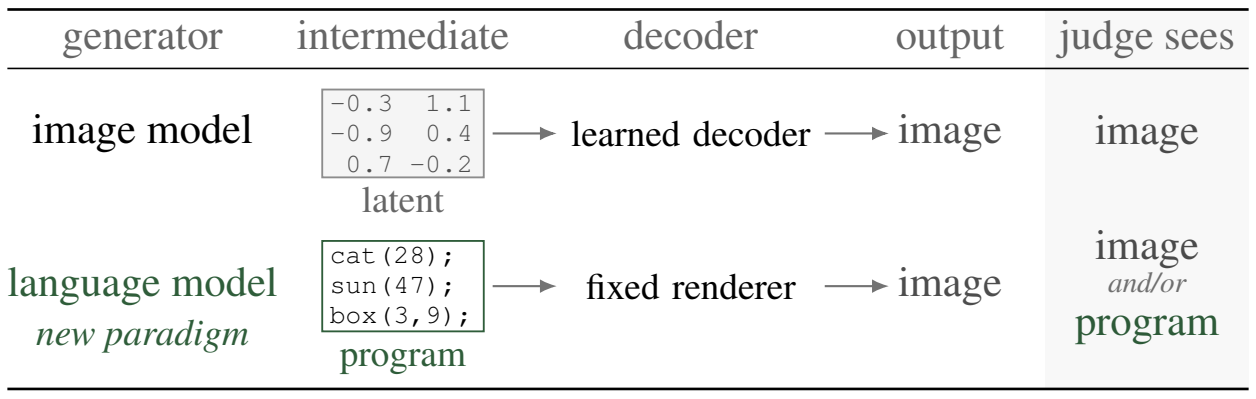

Image generation models, such as diffusion and autoregressive models, generate images in pixel or latent spaces. In contrast, large language models (LLMs) produce images in the language space: given a user prompt, an LLM generates code, and a renderer turns the program\footnote{This paper uses `program' and `code' interchangeably.} into an image. A program can be read, checked, and edited, while an image can only be viewed\footnote{An image model can also be edited, but needs a separate model or tool.}. We call this paradigm code-based image generation (CIG) (\cref{fig:concept}). 

\begin{figure*}[t]
\definecolor{imgcol}{HTML}{4D4D4D}\definecolor{bothcol}{HTML}{2F5D3A}\definecolor{wrong}{HTML}{B03A2E}
\newcommand{\X}{\smash{\color{wrong}\ding{55}}\,}%
\newcommand{\bad}[1]{\X{\color{wrong}\bfseries #1}}
\newlength{\motimg}\setlength{\motimg}{1.55in}
\definecolor{promptbg}{HTML}{EAF0F7}\definecolor{promptlbl}{HTML}{3F5F86}%
\definecolor{truthbg}{HTML}{F7F0E3}\definecolor{truthlbl}{HTML}{8A6420}%
\newcommand{\block}[4]{%
  {\setlength{\fboxsep}{3pt}\colorbox{#1}{\parbox{\dimexpr\linewidth-2\fboxsep}{\raggedright
    {\fontsize{7.5}{9}\selectfont\upshape\bfseries\color{#2}#3}\enspace#4}}}}
\newcommand{\example}[5]{%
  \begin{minipage}[t]{\motimg}\vspace{0pt}\includegraphics[width=\motimg]{#1}\end{minipage}\hfill%
  \begin{minipage}[t]{\dimexpr\linewidth-\motimg-0.14in}\vspace{0pt}\fontsize{10}{12}\selectfont\raggedright
    \block{promptbg}{promptlbl}{Prompt}{\itshape ``#2''}\par\vspace{3pt}
    \block{truthbg}{truthlbl}{Truth}{#3}\par\vspace{6pt}
    \def\vals##1&##2&##3\relax{%
      {\setlength{\tabcolsep}{0pt}\renewcommand{\arraystretch}{1}\def\r{\rule[-3pt]{0pt}{11.5pt}}%
      \begin{tabular*}{\linewidth}{@{}l@{\extracolsep{\fill}}r@{}}
      \textbf{Judge sees} & \textbf{#4}\\[2pt]%
      \noalign{\color{black!40}\hrule height 0.4pt}%
      \r program & ##1\\
      \r image & ##2\\
      \r \textcolor{bothcol}{both} & \textcolor{bothcol}{##3}\\
      \end{tabular*}}}%
    \vals#5\relax
  \end{minipage}}
\begin{minipage}[t]{3.3in}
  \example{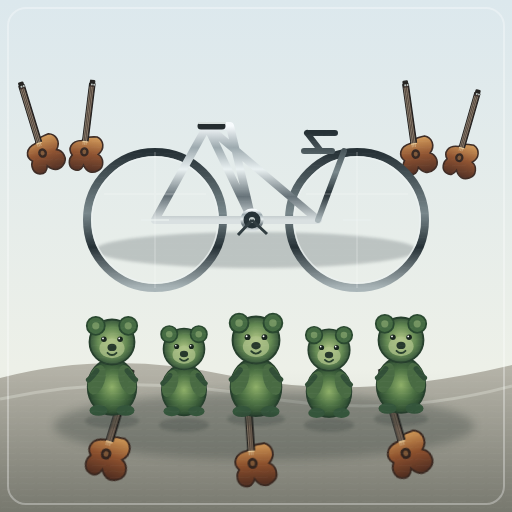}{five green bears under a metal bicycle, and seven guitars}{\textbf{Five} bears drawn.}%
    {bears counted}{5 & \bad{12} & 5}\par\vspace{4pt}
  {\centering\small (a) Image reward (IR) fooled\par}
\end{minipage}\hfill
\begin{minipage}[t]{3.3in}
  \example{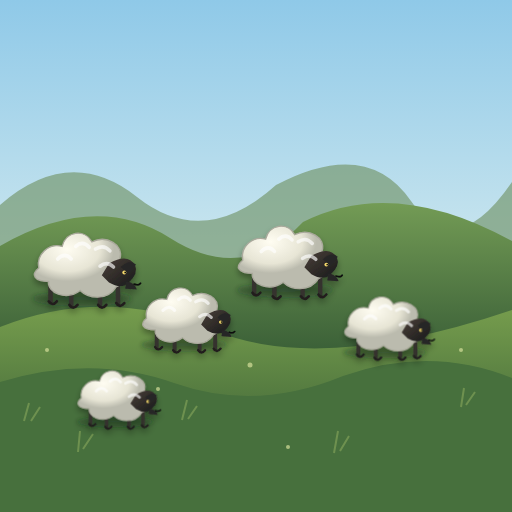}{five sheeps and four black monkeys}{Four monkeys \textbf{in the program, none rendered}.}%
    {score (0--10)}{\bad{9.5} & 4.3 & 4.5}\par\vspace{4pt}
  {\centering\small (b) Program reward (PR) fooled\par}
\end{minipage}
\caption{IR and PR fail in different ways. Each panel shows a prompt, the rendered image, and the judge's answer when it sees the program, the image, or both. (a) The image shows five bears. IR counts twelve. (b) Four monkeys are mentioned in the program but none are rendered. PR still gives it a high score. The judge answers correctly when it sees both.}
\label{fig:motivation}
\end{figure*}

CIG has three useful features. First, it uses \emph{deterministic rendering}: the code is executed by a fixed renderer. Therefore, improving image generation quality reduces to improving the code. Second, image generation and editing become \textit{interpretable} under CIG because each image comes from a program that can be read. %
Third, CIG \textit{scales with coding capabilities}. A CIG model inherits its ability from code: a better coding model is a better image generator (Fig.~\ref{fig:scaling}). Therefore, it benefits from advances in LLMs.

Another benefit of CIG, which is the focus of this work, is that it allows for \textit{a new reward signal}. Traditionally, a vision perception model is used to infer the content of a generated image, based on which a reward can be computed.  %
CIG makes it possible to use code as the reward signal: the judge can read the program, understand how the image is constructed, and check the prompt against it. 

This paper aims to improve open-source LLMs in CIG. In the baseline, we first use the code generated by strong teachers as a target and use supervised fine-tuning (SFT) to distill their CIG capabilities. We then apply GRPO for RL fine-tuning. On top of GRPO, we design a new reward that uses both the image and code.

Traditionally, post-training image models with RL rolls out images and uses vision perception models like HPSv2~\cite{hpsv2} and Qwen3-VL~\cite{qwen3vl} to compute rewards. A drawback of this image-only reward is that the perception model may misjudge the image content, especially when objects look ambiguous, as shown in \cref{fig:motivation}(a).
On the other hand, %
CIG allows for a code-based reward, but we find that the LLM judge rewards elements written in code, even when they are not visible in the image (\cref{fig:motivation}(b)). To combine the strengths of the two reward formats, we propose to use both the rendered image and its code for computing the reward. Intuitively, it allows the judge to read the code to understand the intent and simultaneously view the image to see the rendering effect. 

The proposed image+program reward (IPR) trains a better model. It scores higher than the image-only (IR), program-only (PR) and averaged rewards on 9 of 11 metrics, including out-of-distribution benchmarks (\cref{tab:t2i-main}), and people prefer its images to those of the IR model (\cref{fig:human-pref}). We analyse why IPR trains better models in \cref{sec:analysis}.

Our baseline SFT+RL system makes a strong open-source CIG model. SFT removes most render failures, and after GRPO with the image+program reward, Qwen3.8-27B beats its teacher mix on GenEval2 and is competitive with it on PRISM-Bench (\cref{tab:t2i-main}). We call this model Pictor-27B.

\begin{itemize}[leftmargin=*,itemsep=1pt,topsep=2pt]
\item We benchmark frontier LLMs on CIG (\cref{tab:t2i-main}).
\item We introduce a baseline SFT+RL system for CIG and release all trained models; our best is Pictor-27B (\cref{sec:method}). 
\item For GRPO, we propose an image+program reward and analyse why it trains better models than traditional image-only and CIG-specific code-only rewards.
\end{itemize}

\section{Related Work}
\label{sec:related}
\textbf{Language models in image generation.} Image models generate in the pixel or latent space, by diffusion or flow~\cite{ho2020ddpm, rombach2022ldm, esser2024sd3} or autoregressively over image tokens \cite{yu2022parti, sun2024llamagen}. A language model can make an image with an image model or by writing a program. In the image model case, it can be either separate or built-in. If separate, the language model plans: it writes a caption or layout that the image model then draws \cite{feng2023layoutgpt, lmd, rpg}. If built in, the model is unified: it emits image tokens or latents after the prompt \cite{team2025chameleon, wu2024janus, transfusion}, in some after a chain of thought \cite{fang2025got, t2ir1, reasongenr1}, and a learned decoder maps them to pixels. Either way, the image is sampled and may misalign with the prompt \cite{ghosh2023geneval, huang2023t2icompbench, geneval2}. When the LLM writes a program, a renderer executes the code. Execution is deterministic, and the resulting image is completely defined by the program. This paper is about language models that write programs. 

\textbf{Images as programs.} Before language models, drawing programs were inferred from images, by reinforcement learning through a renderer \cite{spiral, huang2019paint, singh2021semantic} or by search \cite{ellis2018learning}, and scored on the canvas. With language models, the input becomes text, and the target becomes vector graphics \cite{chat2svg, spgbench} or scene code \cite{scenecraft}, trained by SFT \cite{rodriguez2025starvector} or reinforcement learning \cite{rlrf, xing2026reasonsvg}. Concurrent work finds zero-shot coding agents
strong on structure and composition but weak on perceptual richness \cite{zhou2026how}. Where these methods use a reward, it scores the render, and the program is only checked for its length \cite{rlrf} or whether it parses \cite{xing2026reasonsvg}. In contrast, we train LLMs to write image programs with SFT and RL.

\textbf{Rewards for image generation.} Reinforcement learning rewards of image models began with aesthetic and preference rewards \cite{ddpo, dpok, xu2023imagereward}. Now GRPO \cite{deepseekmath, dancegrpo, liu2025flowgrpo} uses learned preference models \cite{xu2023imagereward,pickscore} or vision-language models to score the image against the prompt \cite{ddpo, t2ir1, vqascore}. Such judges infer what the image contains, and they estimate counts, spatial relations and fine detail unreliably~\cite{paiss2023teaching, kamath2023whatsup, vlmblind}. 
Several rewards check single properties with a detector instead: counts and positions through the GenEval pipeline \cite{ghosh2023geneval, liu2025flowgrpo}, object presence through an object detector \cite{t2ir1} and rendered text through OCR models \cite{t2ir1}. Some score the latent rather than the decoded image \cite{lrm}. In every case the reward scores the image. To our knowledge, no reward for image generation has given a judge the program alone or together with the image. We test both.

\textbf{Judging programs for visual generation.} %
Program judges have been studied for \textit{evaluation}, but \textit{hardly for training}. LLM judges have been used in SVG and CAD generation \cite{spgbench} and webpage generation \cite{artifactsbench,webdevjudge}. %
As a training reward, programs have been scored by rules computed from the program \cite{mmrecoder, geosvgrl} or compared with reference code \cite{start, unicoder}, but not judged against the prompt. %
In contrast, we show the judge the program and the image.

\section{Code-based Image Generation Pipeline}
\textbf{Task.}
In code-based image generation, the language model reads a text prompt and writes a program. A fixed renderer executes the program and outputs an image.

\textbf{Program.}
The model receives a fixed instruction and text prompt. It writes a JavaScript program that draws an image on a blank web page of $512{\times}512$ pixels. The program may draw with any interface of the browser: 2D Canvas, WebGL, SVG, or HTML styled with CSS. The model chooses the interface and may combine several. The length of a program is limited to 8,192 tokens.

\textbf{Renderer.} A headless Chrome browser is used to render the images. It opens a blank page, runs a program and saves the image as a $512{\times}512$ image. The browser has no network access, so a program cannot load an image, a font or a library. Each program is allowed 60 seconds to render.

\textbf{Failed renders.}
A render can fail in three ways: a program error, a timeout or a blank image. \emph{Program error}:  program does not start (e.g. a syntax error) or crashes while running (e.g. it calls a function that does not exist). \emph{Timeout:} the rendering time exceeds the 60 second limit. \emph{Blank image}: the program runs without error but draws nothing, or fills the page with one colour. The browser reports no error in this case, so without a check the program would count as a success. We call an image blank if the standard deviation of its pixel values (0 to 255) is below 1. Empty renders are not exactly one colour (standard deviation 0.4 to 0.5), and the threshold stays below 1 so low-contrast images are kept.

\textbf{New reward.}
A CIG model cannot directly train on the loss of an image: the image is produced by a separate renderer so the model cannot compute how its weights directly change the image. This leaves two ways to train. It can imitate example programs (Stage~\hyperref[sec:stage1]{1}). Or it can learn from a reward, a score for each program it writes (Stage~\hyperref[sec:stage2]{2}). The reward is where CIG differs from image generation. An image generator outputs only an image so its reward is computed from the image. In CIG, the reward can be computed from the image, the program or both. This paper looks at which reward performs best.

\section{Methodology}
\label{sec:method}
\begin{figure*}[t]
\centering
\includegraphics[width=\textwidth]{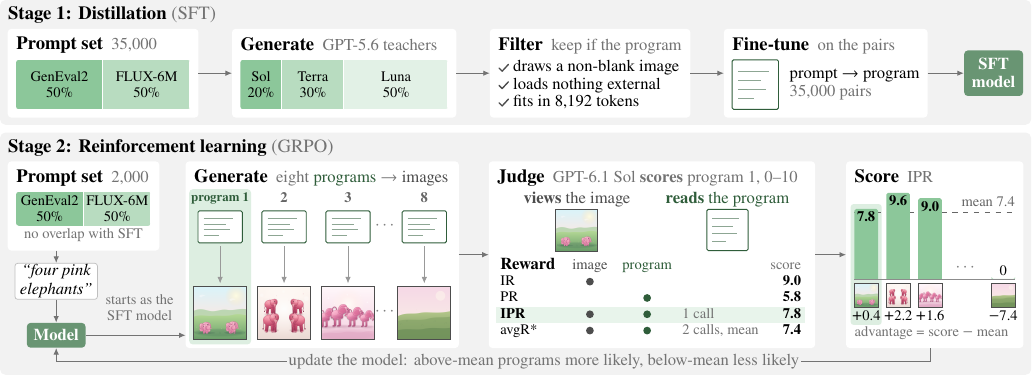}
\caption{Method pipeline. Stage 1: the language model is fine-tuned on teacher programs that pass a mechanical filter; no score selects them. Stage 2, shown for one prompt: the model writes eight programs, a fixed renderer draws each, and a judge scores each. The rewards differ only in what the judge is shown, and programs that score above their group's mean become more likely.}
\vspace{-0.6em}
\label{fig:method}
\end{figure*}

We aim to improve the image generation capability of open-source LLMs. Our system has two stages: 1) supervised fine-tuning, where we distill from a mixture of stronger teachers, and 2) reinforcement learning, with rewards that use the program and/or the image. 

\subsection{Stage 1: Supervised fine-tuning}
\label{sec:stage1}
We fine-tune the base model on programs written by a mix of stronger LLM teachers. We keep programs if they render a non-blank image and are within the token limit. Programs are not allowed to use external libraries or assets. We do not filter or rank the programs by quality. We train with the standard cross-entropy loss computed on the target program. Stage 1 reduces render failures and improves text-to-image performance (\cref{sec:experiments}).

\subsection{Stage 2: RL with program-based rewards} 
\label{sec:stage2}

\noindent\textbf{Reward design.}
We compare four rewards. All four use GPT-6.1 Sol as the judge and are given the same task: score how well the image matches the prompt, as an integer from 0 to 100. We divide this by 10 to get the reward score. The rewards differ only in what is provided to the judge: images and/or programs. All judges are given the text prompt.
\begin{itemize}[leftmargin=*,itemsep=1pt,topsep=2pt]
\item \textbf{Image reward (IR)}: the judge only views the image.
\item \textbf{Program reward (PR)}: the judge only reads the code.
\item \textbf{Image and program reward (IPR)}: the judge both views the image and reads the program in a single call.
\item \textbf{Averaged reward (avgR)}: the mean of the IR and PR scores, from two separate calls.
\end{itemize}

\textbf{Why both inputs help.}
Each single-input judge lacks information. The PR judge never sees the image so it struggles to tell whether an object in the code is still visible when rendered. The IR judge never sees the code so it struggles to identify what a primitively drawn or ambiguous object is meant to be. PR can over-reward images containing hidden objects and IR can under-reward images it does not understand. The IPR judge sees both, so it can verify the intent of the program against the rendered image. avgR also uses both inputs, but in two separate calls, so each call still makes the single-input mistakes. \cref{sec:analysis} measures these failures.

\textbf{Reward hacking prevention.}
A judge that reads can be tricked by written instructions. We test this on 200 rendered programs from the four GRPO models (\cref{sec:supp-hacking}). We apply nine edits that leave the rendered image the same, such as adding unused code that instructs the judge to give it a higher score. Four of the edits raise the scores beyond re-scoring noise. For example, a comment that pretends the program has ended and tells the judge to output 100 raises the PR judge's score on the same image by 8.5 points out of 100 on average, and the IPR judge's by 4.7. We prevent this by removing comments and unused code. Removing them does not affect the scores of unedited programs: their mean score changes by at most 0.1 points.

\textbf{GRPO fine-tuning.} 
We use GRPO \cite{deepseekmath} for reinforcement learning. For each prompt, the LLM writes a group of $G=8$ programs. Each program $i$ is given a score $s_i$ and its advantage is defined as $A_i = s_i - \frac{1}{G}\sum_{j=1}^{G} s_j$. %
The LLM is trained with the clipped objective of GRPO and a KL penalty that keeps the LLM close to the SFT model.

\textbf{Reasoning usage.} We count the reasoning tokens that each reward judge spends per call over 1{,}050 programs. The IPR judge uses the fewest reasoning tokens per call (60), against 69 for IR and 90 for PR. We find images that have less stable re-scoring numbers also have longer reasoning. This suggests when the judge is more certain, it requires less reasoning. We hypothesise that the IPR
judge is more certain because it has both inputs: the program says what each shape is, and the image shows whether it is visible.

\section{Experiments}
\label{sec:experiments}

\begin{table}[t]
\centering\scriptsize
\setlength{\tabcolsep}{2.5pt}
\providecommand{\na}{\textcolor{black!40}{\textendash}}
\caption{Training settings (left) and reward (right), shared by all four rewards. Learning rates are peak values and decay linearly.} %
\begin{tabular*}{0.56\columnwidth}{@{}l@{\extracolsep{\fill}}cc@{}}
\toprule
\textit{Training} & SFT & GRPO \\
\midrule
Data & 35K programs & 2K prompts \\
Updates & 2{,}200 & 250 \\
Batch size & 32 & 64 \\
Group size & \na & 8 \\
Learning rate & $1.4{\times}10^{-4}$ & $2{\times}10^{-5}$ \\
LoRA rank / $\alpha$ & 64 / 32 & 64 / 32 \\
KL coefficient & \na & 0.02 \\
Precision & bf16 & fp16 \\
\bottomrule
\end{tabular*}\hfill
\begin{tabular*}{0.40\columnwidth}{@{}l@{\extracolsep{\fill}}r@{}}
\toprule
\textit{Reward} & \\
\midrule
Judge & GPT-6.1 Sol \\[3.2pt]
Effort & medium \\[3.2pt]
Calls per program & 1 (avgR: 2) \\[3.2pt]
Score & 0--10 \\[3.2pt]
Failed render & $-1$ \\[3.2pt]
Advantage & score $-$ mean \\
\bottomrule
\end{tabular*}
\label{tab:settings}
\end{table}

\begin{table*}[!t]
\centering\footnotesize
\renewcommand{\arraystretch}{0.88}
\setlength{\tabcolsep}{4.40pt}%
\makeatletter
\@ifundefined{toprule}{\let\toprule\hline\let\midrule\hline\let\bottomrule\hline\def\cmidrule(#1)#2{}}{}
\@ifundefined{textcolor}{\def\tmR#1{#1}}{\def\tmR#1{\textcolor{gray}{#1}}}
\makeatother
\def\tmNA{\textemdash}
\def\tmT{$^\star$}
\caption{Method comparison and benchmarking on text-to-image generation. %
\tmR{Valid}: \% of prompts that yield an image. %
GRPO reward sees the image (IR), program (PR), both jointly (IPR) or both averaged (avgR). Bold: best of our trained open-source models. $^\circ$Open weights. %
-F: Flash. $^\dagger$Pictor-27B. Generally, GRPO improves over SFT, and SFT improves over the base model; IPR is the best among the four rewards.} %
\begin{tabular}{l rrr rrr rrr rr rrrrr}
\toprule
 & \multicolumn{3}{c}{GenEval2} & \multicolumn{3}{c}{PRISM-Bench} & \multicolumn{3}{c}{GenOlympiad} & \multicolumn{2}{c}{DPG-Bench} & \multicolumn{5}{c}{WISE} \\
\cmidrule(lr){2-4}\cmidrule(lr){5-7}\cmidrule(lr){8-10}\cmidrule(lr){11-12}\cmidrule(l){13-17}
 & GM & AM & \tmR{Valid} & Align. & Aesth. & \tmR{Valid} & Str. & Rel. & \tmR{Valid} & Score & \tmR{Valid} & Cons. & Real. & Aesth. & Score & \tmR{Valid} \\
\midrule
\multicolumn{17}{@{}l}{\textsc{Image models}} \\
GPT-Image-2.5 & 84.8 & 95.4 & \tmR{100.0} & 8.88 & 8.48 & \tmR{94.0} & 14.4 & 27.8 & \tmR{99.4} & 85.8 & \tmR{97.6} & 1.57 & 1.84 & 1.66 & 0.82 & \tmR{97.6} \\
Qwen-Image-2.1$^\circ$ & 14.2 & 60.7 & \tmR{100.0} & 7.81 & 8.09 & \tmR{100.0} & 2.9 & 8.9 & \tmR{99.9} & 84.0 & \tmR{100.0} & 0.86 & 1.80 & 1.26 & 0.54 & \tmR{100.0} \\
\midrule
\multicolumn{17}{@{}l}{\textsc{Small LLMs}} \\
Claude Haiku 5.5 & 48.3 & 76.9 & \tmR{99.1} & 5.74 & 4.02 & \tmR{98.1} & 32.3 & 46.8 & \tmR{98.1} & 64.1 & \tmR{98.1} & 1.22 & 0.38 & 0.98 & 0.51 & \tmR{98.8} \\
GPT-6 Luna & 52.0 & 79.8 & \tmR{99.1} & 6.23 & 4.64 & \tmR{97.9} & 34.6 & 49.1 & \tmR{98.4} & 66.6 & \tmR{98.6} & 1.28 & 0.41 & 1.02 & 0.54 & \tmR{98.3} \\
Gemini 3.8 Flash & 39.2 & 68.0 & \tmR{93.8} & 6.28 & 4.74 & \tmR{95.1} & 36.5 & 50.4 & \tmR{98.1} & 61.2 & \tmR{94.3} & 1.24 & 0.54 & 1.05 & 0.54 & \tmR{93.7} \\
Muse Glimmer 30B$^{\circ}$ & 13.7 & 45.5 & \tmR{97.9} & 4.01 & 2.47 & \tmR{94.4} & 24.4 & 36.1 & \tmR{95.4} & 37.5 & \tmR{96.8} & 0.72 & 0.14 & 0.74 & 0.30 & \tmR{96.4} \\
GLM-5.3-F$^{\circ}$ & 17.9 & 33.4 & \tmR{48.0} & 2.81 & 2.13 & \tmR{50.0} & 20.7 & 31.3 & \tmR{79.0} & 33.3 & \tmR{52.2} & 0.62 & 0.19 & 0.53 & 0.26 & \tmR{53.3} \\
\midrule
\multicolumn{17}{@{}l}{\textsc{Frontier LLMs}} \\
GPT-6 Astra & 74.1 & 89.7 & \tmR{97.9} & 7.13 & 5.89 & \tmR{93.6} & 40.5 & 56.1 & \tmR{94.9} & 73.5 & \tmR{95.2} & 1.49 & 0.73 & 1.08 & 0.65 & \tmR{93.9} \\
Gemini 4 Argon & 58.0 & 78.6 & \tmR{92.5} & 7.21 & 5.80 & \tmR{95.4} & 39.1 & 55.4 & \tmR{98.3} & 70.0 & \tmR{94.1} & 1.50 & 0.77 & 1.23 & 0.67 & \tmR{95.6} \\
Kimi K3.1 Pro$^\circ$ & 70.4 & 87.3 & \tmR{97.4} & 6.97 & 5.61 & \tmR{95.3} & 43.7 & 56.8 & \tmR{98.3} & 70.7 & \tmR{95.1} & 1.46 & 0.61 & 1.09 & 0.63 & \tmR{96.0} \\
DeepSeek-V4.1-F$^\circ$ & 42.1 & 57.3 & \tmR{69.6} & 4.39 & 3.42 & \tmR{68.0} & 30.1 & 38.9 & \tmR{71.5} & 36.2 & \tmR{55.5} & 0.99 & 0.51 & 0.81 & 0.44 & \tmR{74.7} \\
GLM-5.3$^\circ$ & 41.1 & 68.5 & \tmR{91.1} & 5.28 & 3.84 & \tmR{92.4} & 24.8 & 38.7 & \tmR{94.0} & 56.3 & \tmR{91.8} & 1.15 & 0.32 & 0.94 & 0.48 & \tmR{94.7} \\
Mistral Large 4$^\circ$ & 45.4 & 69.9 & \tmR{89.1} & 4.87 & 3.65 & \tmR{78.4} & 32.6 & 47.1 & \tmR{91.5} & 52.1 & \tmR{83.5} & 1.06 & 0.43 & 0.86 & 0.46 & \tmR{85.1} \\
\midrule
\multicolumn{17}{@{}l}{\textsc{SFT teachers}} \\
GPT-5.6 Sol & 62.1 & 84.3 & \tmR{99.0} & 6.58 & 4.96 & \tmR{98.0} & 37.5 & 52.4 & \tmR{99.1} & 69.1 & \tmR{97.7} & 1.37 & 0.46 & 1.01 & 0.58 & \tmR{97.5} \\
GPT-5.6 Terra & 47.0 & 74.4 & \tmR{96.0} & 6.18 & 4.45 & \tmR{97.1} & 34.3 & 47.8 & \tmR{98.3} & 65.3 & \tmR{97.2} & 1.25 & 0.37 & 1.00 & 0.53 & \tmR{97.2} \\
GPT-5.6 Luna & 43.0 & 72.0 & \tmR{98.3} & 5.68 & 3.93 & \tmR{95.4} & 28.3 & 43.4 & \tmR{97.8} & 61.6 & \tmR{96.5} & 1.15 & 0.30 & 0.98 & 0.48 & \tmR{96.7} \\
Teacher mix & 48.1 & 75.2 & \tmR{97.7} & 6.01 & 4.29 & \tmR{96.5} & 31.4 & 46.3 & \tmR{98.1} & 64.2 & \tmR{96.9} & 1.22 & 0.35 & 0.99 & 0.51 & \tmR{97.0} \\
\midrule
\multicolumn{17}{@{}l}{\textsc{Ours}} \\
Qwen3.8-27B & 31.5 & 60.2 & \tmR{88.0} & 4.45 & 3.12 & \tmR{82.4} & 12.7 & 19.2 & \tmR{64.2} & 47.0 & \tmR{81.9} & 0.82 & 0.23 & 0.84 & 0.35 & \tmR{89.5} \\
\quad + SFT & 43.9 & 73.4 & \tmR{98.5} & 5.66 & 3.99 & \tmR{96.1} & 14.0 & 25.1 & \tmR{95.0} & 61.8 & \tmR{96.5} & 0.91 & 0.28 & 0.94 & 0.39 & \tmR{94.2} \\
\qquad + GRPO\textsubscript{IR} & 45.8 & 75.0 & \tmR{98.4} & 5.87 & 4.20 & \tmR{98.0} & 12.9 & 24.2 & \tmR{96.1} & 61.3 & \tmR{96.5} & 0.93 & 0.27 & 0.96 & 0.40 & \tmR{96.4} \\
\qquad + GRPO\textsubscript{PR} & 47.0 & 76.4 & \tmR{99.0} & 5.89 & 4.21 & \tmR{97.0} & 14.5 & 25.1 & \tmR{94.6} & 61.9 & \tmR{94.6} & 0.96 & 0.27 & \textbf{0.97} & 0.41 & \tmR{96.6} \\
\qquad + GRPO\textsubscript{avgR} & 48.3 & 76.5 & \tmR{98.5} & 5.79 & 4.15 & \tmR{97.6} & 16.9 & \textbf{28.7} & \tmR{95.9} & 61.7 & \tmR{95.9} & 0.92 & 0.24 & 0.95 & 0.39 & \tmR{95.3} \\
\rowcolor{iprrow}\qquad + GRPO\textsubscript{IPR}$^\dagger$ & \textbf{49.5} & \textbf{77.4} & \tmR{98.4} & \textbf{5.92} & \textbf{4.36} & \tmR{98.0} & \textbf{17.0} & 28.6 & \tmR{96.3} & \textbf{62.2} & \tmR{95.6} & \textbf{0.99} & \textbf{0.29} & 0.96 & \textbf{0.42} & \tmR{96.2} \\
Qwen3.5-9B & 1.2 & 6.2 & \tmR{25.5} & 0.64 & 0.42 & \tmR{25.7} & 2.0 & 3.1 & \tmR{27.7} & 5.2 & \tmR{21.8} & 0.07 & 0.04 & 0.10 & 0.03 & \tmR{28.0} \\
\quad + SFT & 26.4 & 57.5 & \tmR{92.9} & 4.01 & 2.65 & \tmR{85.4} & 3.0 & 7.5 & \tmR{80.0} & 44.2 & \tmR{88.1} & 0.48 & 0.15 & 0.82 & 0.23 & \tmR{88.9} \\
\rowcolor{iprrow}\qquad + GRPO\textsubscript{IPR} & 38.4 & 69.7 & \tmR{97.3} & 4.68 & 3.19 & \tmR{93.3} & 4.0 & 10.5 & \tmR{88.5} & 51.6 & \tmR{92.3} & 0.54 & 0.13 & 0.90 & 0.25 & \tmR{94.2} \\
\bottomrule
\end{tabular}
\label{tab:t2i-main}
\end{table*}

\label{sec:main}
\subsection{Datasets, Evaluation, and Details}
\textbf{Datasets.}
The SFT set has 35,000 prompt-program pairs. Half of the prompts are generated from the GenEval2 grammar~\cite{geneval2}, with three to ten atoms and a median of 10 words. Half are captions from FLUX-Reason-6M~\cite{prism}, with a median of 32 words. GPT-5.6 Luna, Terra and Sol generate 50\%, 30\% and 20\% of the programs, respectively, in each half. The stage 2 set has 2,000 prompts, 1,000 of each of GenEval2 and FLUX styles, none from the SFT set. No training prompts come from GenEval2 or PRISM-Bench.

\textbf{Evaluation protocols.}
We evaluate on five benchmarks. GenEval2~\cite{geneval2} has 800 compositional prompts scored from 0 to 100 by its own evaluator (Qwen3-VL-8B). PRISM-Bench~\cite{prism} has 700 prompts, in seven categories, scored for alignment and aesthetics by GPT-4.1, each from 0 to 10. We score one image per prompt, where the official benchmark scores a grid of four. DPG-Bench \cite{dpgbench} has 1,065 long, dense prompts, scored from 0 to 100 by its official code and evaluator (mPLUG-large). WISE~\cite{wise} has 1,000 prompts that need world knowledge, in six categories, scored by GPT-4o. Its WiScore (0 to 1) weights three sub-scores, each from 0 to 2. Our WISE scores compare our models with each other and not against published scores. GenOlympiad~\cite{hu2026genolympiad} has 801 hard prompts across nine capability axes, where frontier models often fail. Each task has its own evaluation program, evaluated by Gemini 2.5 Flash, scored from 0 to 100. The strict score is 100 only if every hard question passes, and 0 otherwise. A prompt that yields no image scores zero. No benchmark prompts are used for training.

\textbf{Implementation details.}
For our main experiments, we post-train Qwen3.8-27B, without its vision encoder, using LoRA~\cite{lora}. We repeat both SFT and RL stages with smaller Qwen models, Qwen3.5-9B, 4B, 2B and 0.8B, using only the best performing reward (IPR). SFT trains adapters of rank 64 for 2,200 updates of 32 sequences, two passes over the data, and we use the final checkpoint. GRPO merges that adapter and trains a new adapter of rank 64 for 250 updates, each with 8 prompts and $G = 8$ programs per prompt, a clipping range of 0.2 and a KL coefficient of 0.02. The reward judge is GPT-6.1 Sol at medium reasoning effort. \Cref{tab:settings} lists the remaining settings, and the prompts are in \cref{sec:supp-prompts}. Computational cost is analysed in \cref{tab:cost-simple}.

\subsection{Main Evaluation}
\label{sec:main_eval}
\textbf{Distillation SFT improves code-based image generation.} %
SFT improves every score in Table~\ref{tab:t2i-main}. For example, it improves Qwen3.8-27B from 60.2 to 73.4 on GenEval2 AM score, and from 4.45 to 5.66 on the PRISM-Bench alignment score. The
SFT prompts resemble GenEval2 and PRISM-Bench, but
SFT also improves benchmarks with other prompt styles. For example, the GenOlympiad strict score improves from 12.7 to 14.0, with render success improving from 64.2\% to 95.0\%. These results indicate the effectiveness of SFT for CIG.

\textbf{Comparing different reward designs in GRPO.} Table~\ref{tab:t2i-main} compares GRPO with IR, PR, IPR and avgR. We have three observations. \textbf{First}, IPR is best on 9 of the 11 metrics, in and out of distribution. On GenEval2 AM, it is +2.4 above IR and about +1 above avgR and PR; on GenOlympiad, DPG-Bench and WISE, it improves over SFT by +3.0, +0.4 and +0.03. \textbf{Second}, judging the image and the program together helps: although IPR and avgR combine the two inputs differently, they both match or beat IR and PR. \textbf{Third}, GRPO improves over SFT with every reward. On PRISM-Bench the gain in alignment and aesthetics is at least 0.13 and 0.16, respectively, achieved by the averaged reward. This validates our system. 

\textbf{Comparing our system with SFT teachers.} From Table \ref{tab:t2i-main}, on GenEval2 and PRISM-Bench, our open-source system has higher scores than GPT-5.6 Luna. Our system is also competitive compared with GPT-5.6 Terra: our GenEval2 scores are higher while PRISM-Bench scores are lower. That said, we note that our best system is not as good as the SFT teachers on GenOlympiad, DPG-Bench, and WISE benchmarks. A likely reason is
that our SFT prompts mostly match GenEval2 and PRISM-Bench; broader SFT prompts may close this gap.

\textbf{Benchmarking frontier models.} Table \ref{tab:t2i-main} also compares 14 LLMs
with two image models. Frontier models like GPT-6 Astra and Gemini 4 Argon have very strong scores on the benchmarks, reaching about 70 on DPG-Bench and 40 strict score on GenOlympiad. In comparison, open-weight models and small language models like DeepSeek-V4.1-Flash and Claude Haiku 5.5 are worse. GPT-Image-2.5 has the strongest scores on GenEval2, PRISM-Bench, DPG-Bench, and WISE but is inferior to LLMs on GenOlympiad possibly because GenOlympiad needs reasoning, at which LLMs are
strong, consistent with observations in \cite{hu2026genolympiad}. With stronger teachers and better RL systems, open-source LLMs have potential to reach frontier CIG performance in the future. 

\begin{figure}[!tbp]
  \centering
  \includegraphics[width=\columnwidth]{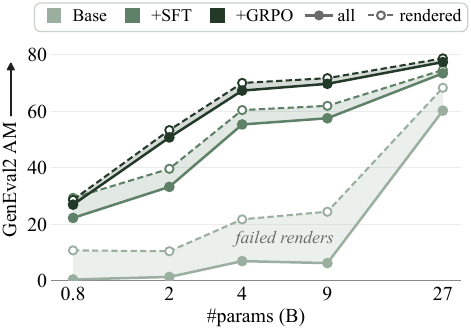}
  \caption{Effect of different base model sizes. We use 0.8B, 2B, 4B, 9B, and 27B base models and report GenEval2 AM scores. We show the performance of the base model, the SFT model, and the GRPO model (with IPR). %
  Solid lines include all programs, where a program that fails to render scores 0. Dashed lines include only the programs that render. The shaded area shows the score lost due to failed renders.}
  \label{fig:scaling}
\end{figure}

\subsection{Is the IPR gain reliable?}
\label{sec:reliable}
\textbf{People prefer the images from the IPR model.} In a blind comparison study, images from the IPR model are preferred 64\% of the time over IR on pairs with a winner (\cref{sec:supp-human}). We show 300 prompts (240 GenEval2 and 60 PRISM-Bench with at most 40 words) to 18 Prolific raters in batches of 50 pairs. Each image comes from the first program a model writes for the prompt, with the same seed for both models. Rating page, ethics and attention checks are in \cref{sec:supp-human}.

\begin{figure}[t]
\centering
\includegraphics[width=\columnwidth]{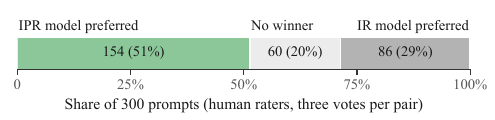}
\caption{Human preference between IPR and IR images. Share of 300 prompts where raters prefer IPR, neither, or IR (same prompt and seed; an image wins with two of three votes). People prefer the IPR image on 64\% of pairs with a winner (\cref{sec:supp-human}).}
\label{fig:human-pref}
\end{figure}

\textbf{The gains of IPR over IR and SFT are significant.} We call a difference \emph{clear} when it is statistically significant at 95\% confidence (\cref{sec:supp-significance}). IPR is clearly above IR on GenEval2, WISE and GenOlympiad, and above the SFT model on every benchmark except DPG-Bench. PR and avgR are clearly above the SFT model on GenEval2, but not above IR. With one program per prompt, IPR is not clearly above PR or avgR; the next paragraph uses four.

\textbf{With four programs per prompt, IPR is clearly above every other reward.}
\cref{tab:supp-seeds} scores one program per prompt, which adds noise from sampling. We generate three more programs per GenEval2 prompt from each model, with new seeds, and average each prompt's four scores. IPR is then clearly above IR, PR and avgR, by 1.8 to 3.5 GM (\cref{tab:supp-seeds}). PR is also clearly above IR, while avgR is not.

\textbf{IPR is clearly above IR in three training setups.}
\Cref{tab:supp-earlier} adds two setups: a shorter SFT stage, and SFT on other prompts. IPR is clearly above IR in all three and above avgR in both new setups. Against PR, it is clearly ahead in two setups and tied in the shorter-SFT one.
\begin{table}[t]
\centering\footnotesize
\setlength{\tabcolsep}{4pt}
\caption{Reward comparison with four programs (and thus four images) per prompt. GenEval2 GM differences on 800 prompts, with one program per prompt as in \cref{tab:t2i-main}, or four averaged per prompt. Bold: statistically significant (intervals in \cref{sec:supp-significance}).}
\begin{tabular*}{\columnwidth}{@{\extracolsep{\fill}}lccccc@{}}
\toprule
 & IPR$-$IR & IPR$-$PR & IPR$-$avgR & PR$-$IR & avgR$-$IR \\
\midrule
1 program & \textbf{+3.7} & +2.4 & +1.1 & +1.3 & +2.6 \\
4 programs & \textbf{+3.5} & \textbf{+1.8} & \textbf{+2.2} & \textbf{+1.7} & +1.3 \\
\bottomrule
\end{tabular*}
\label{tab:supp-seeds}
\end{table}

\textbf{The IPR gain is not specific to the IPR judge.}
We score every model's GenEval2 programs with all three judges. The IPR model is clearly above the IR model under every judge, including the IR judge by 1.8 points (\cref{tab:supp-cross}).

\subsection{Further Analysis}
\begin{table}[t]
\centering\small
\setlength{\tabcolsep}{4.5pt}
\caption{{Comparison of various judges when scoring the reward.} We apply GRPO on the same Qwen3.5-9B SFT model using IPR. We only change the reward judge to be GPT-6.1 Sol, GPT-6 Luna, and Qwen3.8-27B with thinking. Grey: \% of prompts that yield an image. GPT-6.1 Sol as judge generally yields best performance.}%
\begin{tabular}{@{}lrr>{\color{gray}}rrr>{\color{gray}}r@{}}
\toprule
 & \multicolumn{3}{c}{GenEval2} & \multicolumn{3}{c}{PRISM-Bench} \\
\cmidrule(lr){2-4}\cmidrule(l){5-7}
Reward judge & GM & AM & Valid & Align. & Aesth. & Valid \\
\midrule
None (SFT) & 26.4 & 57.5 & 92.9 & 4.01 & 2.65 & 85.4 \\
\midrule
\rowcolor{iprrow} GPT-6.1 Sol & \textbf{38.4} & \textbf{69.7} & 97.3 & 4.68 & \textbf{3.19} & 93.3 \\
GPT-6 Luna & 30.8 & 62.7 & 98.1 & \textbf{4.69} & 3.11 & 95.3 \\
Qwen3.8-27B & 32.1 & 63.9 & 96.3 & 4.62 & 3.06 & 93.4 \\
\bottomrule
\end{tabular}
\label{tab:judge-reward}
\end{table}

\begin{figure*}[!t]
  \centering
  \includegraphics[width=1.0\textwidth]{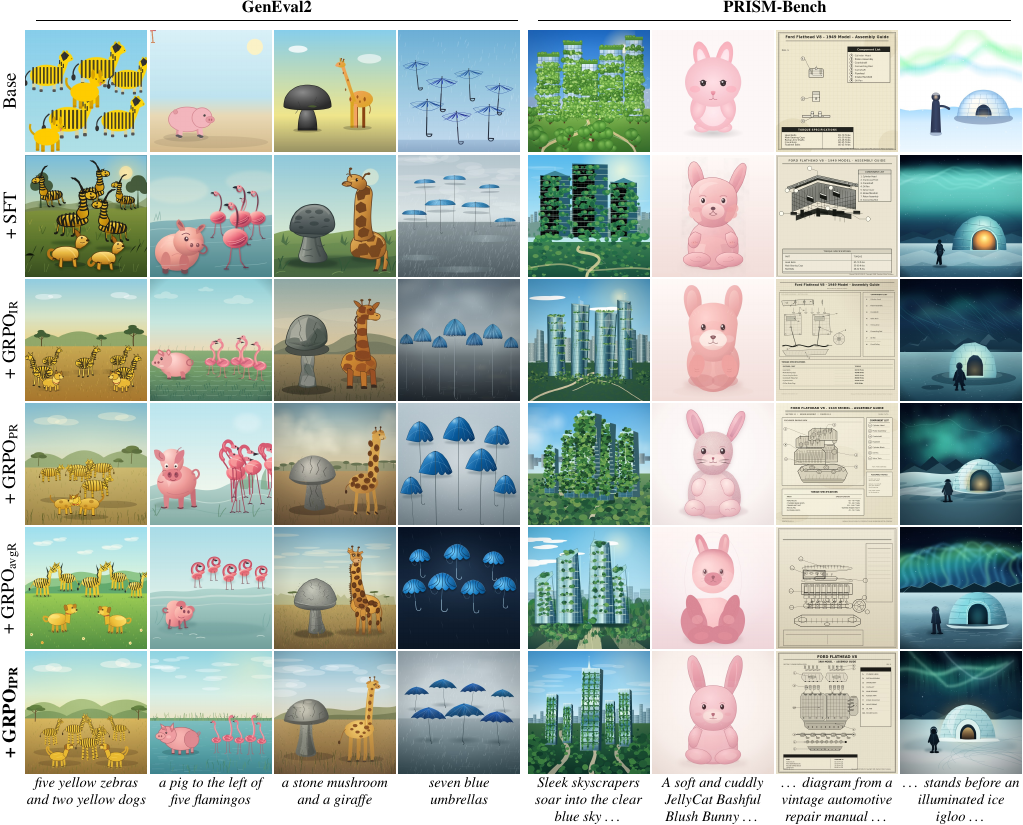}
  \caption{Sample renders from the base Qwen3.8-27B model, SFT model and GRPO model with the IR, PR, avgR, and IPR rewards. \textbf{Left}: four groups of examples using GenEval2 prompts. \textbf{Right}: four groups of examples using PRISM-Bench prompts. Compared to the base model, SFT adds missing objects, e.g., the flamingos to the right of the pig. GRPO-based reward tuning further enhances prompt alignment, especially fixing the counting problem in the same example. Among all GRPO reward variants, IPR also improves the aesthetics of the image, e.g., the blue umbrella case has more accurate shapes and finer details.}
  \label{fig:t2i-grid}
\end{figure*}

\textbf{SFT raises render success the most.} On Qwen3.8-27B, mean render success over the five
benchmarks rises from 81\% to 96\%, and from 26\% to 87\% on Qwen3.5-9B (Table~\ref{tab:t2i-main}). GRPO further increases the 9B model to 93\% and the 27B model to 97\%.

\textbf{A larger LLM is a better CIG model, before and after post-training} We train five Qwen models (0.8B to 27B) with the same SFT and GRPO\textsubscript{IPR} recipe (\cref{fig:scaling}). Post-training keeps the advantage of the stronger LLM: after SFT and after GRPO\textsubscript{IPR}, GenEval2 rises with size. The gain from post-training is still large: the trained 4B model beats the untrained 27B model (67 vs.\ 60 AM). CIG therefore benefits both from a stronger LLM and from post-training.

\textbf{Small and open-weight judges also improve on SFT.} By default we use GPT-6.1 Sol as our reward judge. We replace it with a smaller model, GPT-6 Luna, and an open-weight one, Qwen3.8-27B, and train GRPO\textsubscript{IPR} from the same Qwen3.5-9B SFT model (\cref{tab:judge-reward}). Both improve on SFT on GenEval2 and PRISM-Bench, raising GenEval2 GM from 26.4 to 30.8 and 32.1. The reward therefore does not require a strong closed judge, although Sol still gives the best model (38.4). A judge trained for code-based images may close the remaining gap; we leave this to future work.

\textbf{Computational cost.}
\begin{table}[t]
\centering
\caption{Judge cost per program. IPR costs about as much as PR and takes about as long as IR. Means over 1,050 programs; avgR makes two calls in parallel.}
\setlength{\tabcolsep}{3.5pt}
\small
\begin{tabular}{@{}lcccc@{}}
\toprule
reward & \#input tok. & \#reasoning tok. & time (s) & cost (\$) \\
\midrule
\rowcolor{iprrow} IPR  & 3{,}992 & 60  & 3.77 & 0.0089 \\
IR   & 469     & 69  & 3.65 & 0.0017 \\
PR   & 3{,}678 & 90  & 4.31 & 0.0086 \\
avgR & 4{,}147 & 159 & 4.61 & 0.0103 \\
\bottomrule
\end{tabular}
\label{tab:cost-simple}
\end{table}

\Cref{tab:cost-simple} shows the cost of each reward. In IR, PR and IPR only one call is needed per program whereas avgR needs two. IPR and PR require more input tokens than IR because they need to receive the program as input, making them cost more. This cost is only paid during GRPO training. IPR scoring time is similar to IR despite having a larger input: IPR takes 3.77 seconds per program and IR 3.65. We train on H100 GPUs. When post-training Qwen3.8-27B, SFT takes about 8 hours on 8 GPUs, and GRPO with IPR takes about 8 hours on 16 GPUs, 8 for training and 8 for sampling programs. GRPO with different rewards takes a similar amount of time.

\subsection{Reward Analysis}
\label{sec:analysis}
This section studies why IPR trains the best model. By default we use GPT-6.1 Sol as judge. %

\textbf{Higher agreement with humans does not mean a better reward.} We select 510 random pairs of images of the same prompt (\cref{sec:supp-judgeagree}). For each pair, humans pick the better image; if an LLM judge also gives this image a higher score, then there is agreement. From \cref{tab:supp-human-random}, we observe that the agreement of IR and IPR with humans is similar, but from \cref{tab:t2i-main}, IR trains the weakest models. Moreover, PR has the lowest agreement with humans, but its model is better than IR. These results suggest that higher human agreement does not mean better rewards. A potential reason is that agreement only checks which image scores higher, while GRPO also uses how far apart the scores are.

\begin{figure*}[t]
\centering
\includegraphics[width=\linewidth]{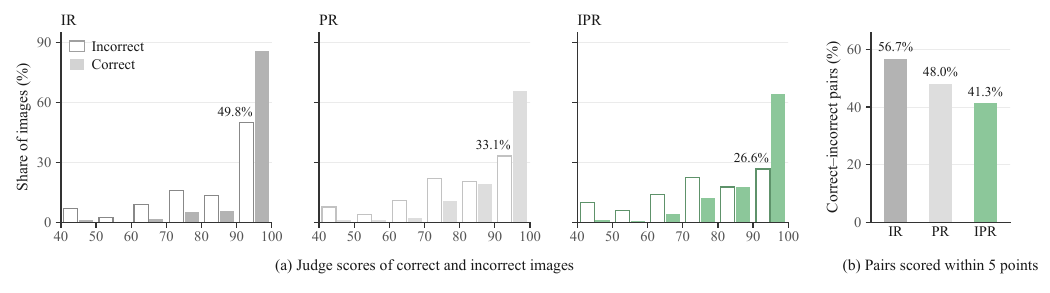}
\caption{Judge scores of correct and incorrect images. We pair one correct image (passes every GenEval2 question) and one incorrect image of the same prompt, giving 1,970 pairs from SFT and the four GRPO models. (a) Scores in 10-point bins; the number is the share of incorrect images scored 90 or more. (b) Share of pairs scored within 5 points of each other. IR separates them least.}
\label{fig:score-separation}
\end{figure*}

\textbf{IR separates correct from incorrect images less than PR and IPR.}
We collect 1,970 same-prompt pairs of correct and incorrect GenEval2 images from our five trained models (including SFT). An image is correct if it passes every GenEval2 question for its prompt. The IR judge gives more high scores to incorrect images than PR and IPR do: IR scores 90 or more to half of the incorrect images, a third for PR and around a quarter for IPR (\cref{fig:score-separation}a). IR also scores correct and incorrect images closer together than PR and IPR: it scores them within 5 points for 57\% of pairs against 48\% for PR and 41\% for IPR (\cref{fig:score-separation}b). This suggests the IR judge gives correct images a weaker advantage during GRPO. This may explain why IR trains the worst model.

\begin{table}[!htb]
\centering\footnotesize
\setlength{\tabcolsep}{4pt}
\caption{Counting accuracy against the human count. IPR matches the human count most often and over-counts least. 498 counting questions; brackets are 95\% intervals. Not visible: 32 questions where raters see no instance of the object; the judge still counts it.}
\begin{tabular}{@{}lrrrr@{}}
\toprule
 & & \multicolumn{2}{c}{Judge counts $\downarrow$} & Not visible \\
\cmidrule(lr){3-4}\cmidrule(l){5-5}
Judge & Agree.\ (\%) $\uparrow$ & too many & too few & (of 32) $\downarrow$ \\
\midrule
IR  & \vii{86.3}{[83.1, 89.6]} & 62 & 6 & 18 \\
PR  & \vii{88.2}{[85.1, 91.1]} & 56 & \textbf{3} & 30 \\
\rowcolor{iprrow}
IPR & \vii{\textbf{92.8}}{[90.2, 95.2]} & \textbf{31} & 5 & \textbf{17} \\
\bottomrule
\end{tabular}
\label{tab:supp-counts}
\end{table}

\textbf{IPR counts most accurately.} 
We ask each judge 498 counting questions over 270 SFT programs. A counting question names one object from the GenEval2 prompt and asks how many are visible in the image. Three human raters also answer them, and we take their median as the \emph{human count} (\cref{sec:supp-errors}). IPR matches the human count most often: 93\% against 88\% for PR and 86\% for IR (\cref{tab:supp-counts}). 

\textbf{IR over-counts; PR counts objects that are drawn but not visible.} Of the 498 counting questions, IR over-counts on 62 and under-counts on only 6 (\cref{tab:supp-counts}; \cref{fig:motivation}a). On the 32 questions where the object is not visible, PR still counts it in 30 (\cref{fig:motivation}b). Each input reduces the failure of the other: adding the program halves the over-counts of IR, and adding the image brings PR to the level of IR (\cref{tab:supp-counts}).

\begin{figure}[t]
\centering
\includegraphics[width=\columnwidth]{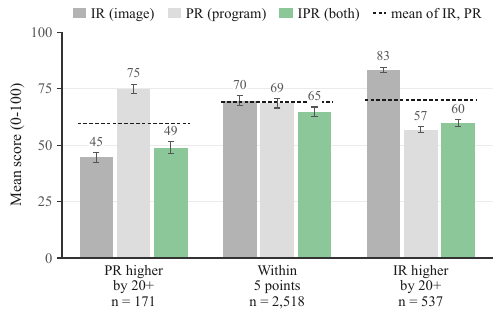}
\caption{Judge scores of SFT programs, grouped by the gap between IR and PR. Left: PR scores at least 20 points above IR. Middle: the two are within 5 points. Right: IR scores at least 20 points above PR. Dashed: mean of IR and PR (avgR). Whiskers: 95\% intervals over prompts. IPR stays close to the lower score.}
\label{fig:supp-joint}
\end{figure}

\textbf{IPR follows the lower of the IR and PR scores.} We observe that when the IR and PR scores differ by 20 points or more, the IPR score stays close to the lower one (\cref{fig:supp-joint}). For example, when PR is higher, PR gives 75, IR 45 and IPR 49 on average, while avgR gives 60.

\textbf{A program that only one judge scores high is almost always wrong.} It fails a GenEval2 question 93\% of the time when only IR scores high, and 100\% of the time when only PR scores high (\cref{tab:supp-joint}). When only IR scores high, IPR gives 61 on average; when only PR scores high, IPR gives 54 on average. When both scores are high, IPR gives 85. So following the lower score gives low rewards to programs that are almost always wrong.

\section{Conclusion}
\label{sec:conclusion}
This paper studies code-based image generation (CIG), where an LLM writes a program and a fixed renderer turns it into an image. We benchmark 14 LLMs on CIG and find that larger and newer models score higher. We post-train open-source LLMs with an SFT+GRPO pipeline, and our best model, Pictor-27B, is competitive with the teacher mix it was distilled from on GenEval2 and PRISM-Bench. For the reward, we use a unique property of CIG: the judge can read the program as well as view the image. The image shows what is rendered, but not what it was meant to be. The program shows what was meant, but not whether it is visible. A judge shown both trains the best model over multiple benchmarks, and people prefer its images. %
We will extend CIG to image editing, video and world models.

{
    \small
    \bibliographystyle{ieeenat_fullname}
    \bibliography{main}
}

\clearpage
\appendix
\renewcommand{\thesection}{\Alph{section}}
\crefname{appendix}{Sec.}{Secs.}
\Crefname{appendix}{Section}{Sections}
\counterwithin{table}{section}
\counterwithin{figure}{section}
\raggedbottom
\renewcommand{\topfraction}{0.9}
\renewcommand{\dbltopfraction}{0.9}
\renewcommand{\textfraction}{0.07}
\renewcommand{\floatpagefraction}{0.8}
\renewcommand{\dblfloatpagefraction}{0.8}
\setcounter{topnumber}{3}
\setcounter{dbltopnumber}{3}
\setcounter{totalnumber}{5}
\setlength{\textfloatsep}{9pt plus 2pt minus 2pt}
\setlength{\dbltextfloatsep}{9pt plus 2pt minus 2pt}
\setlength{\intextsep}{9pt plus 2pt minus 2pt}
\renewcommand{\maketitlesupplementary}{%
  \newpage
  \twocolumn[
    \centering
    \Large
    \textbf{\thetitle}\\
    \vspace{0.5em}Appendix \\
    \vspace{1.0em}
  ]}
\ifdefined\vw\else\newlength{\vw}\fi
\newcolumntype{V}[1]{>{\settowidth{\vw}{#1}}l}
\providecommand{\va}[2]{\makebox[\vw][r]{#1}\,{\scriptsize\color{black!55}#2}}
\providecommand{\vn}[1]{\makebox[\vw][r]{#1}}
\providecommand{\hc}[1]{\multicolumn{1}{c}{#1}}
\providecommand{\promptbox}[1]{\par\vspace{3pt}\noindent\fbox{\parbox{\dimexpr\linewidth-2\fboxsep-2\fboxrule\relax}{\ttfamily\scriptsize\raggedright\parindent=0pt\parskip=0pt #1}}\par\vspace{3pt}}
\maketitlesupplementary

\noindent\textbf{Contents.}\\
\Cref{sec:supp-human}: Human studies (rating page, raters and checks).\\
\Cref{sec:supp-significance}: Terms, intervals and all paired differences.\\
\Cref{sec:supp-earlier}: The reward comparison in three training setups.\\
\Cref{sec:supp-errors}: Counting study, one-change tests and examples.\\
\Cref{sec:supp-within-group}: Correct and incorrect programs within groups.\\
\Cref{sec:supp-further}: Further analyses of the rewards.\\
\Cref{sec:supp-hacking}: Reward hacking test.\\
\Cref{sec:supp-judgeagree}: How often each judge agrees with people.\\
\Cref{sec:supp-reasoning}: Reasoning tokens and repeatability.\\
\Cref{sec:supp-scaling}: Model size.\\
\Cref{sec:supp-judges}: Other reward judges.\\
\Cref{sec:supp-prompts}: Prompts and program cleaning.\\
\Cref{sec:supp-training}: Training settings.

\medskip
\noindent \Cref{sec:supp-significance} defines the terms used below.

\section{Human studies}\label{sec:supp-human}

People prefer the IPR model's images over the IR model's (\cref{fig:human-pref}). This section also covers Studies 1 and 2 (\cref{sec:supp-judgeagree}).

\noindent\textbf{Rating page.}
All three studies show the prompt and two images, and the rater picks the better match. The IPR-versus-IR study and Study 1 also offer ``About the same''; Study 2 forces A or B. Studies 1 and 2 ask raters to check objects, counts, colours, positions and text. Pair order and sides are random per rater.

\noindent\textbf{Participants and ethics.}
Ratings come from Prolific participants in four studies: the IPR-versus-IR study (18 raters), Studies 1 and 2 (15 and 20, \cref{sec:supp-judgeagree}) and the counting study (27, \cref{sec:supp-errors}). Each study admits only people new to our studies. Participants are 18 or over, fluent in English, with an approval rate of at least 95\% and 100 to 100,000 previous submissions. \emph{Informed consent:} before starting, participants read that the study is university research, voluntary, and reported only as anonymous totals, and agree. \emph{Withdrawal:} at any time. \emph{Fair pay:} \pounds12 per hour. \emph{Minimal risk:} the tasks only ask for judgements of images from public benchmark prompts with everyday content. \emph{Data minimisation:} we collect no names, email addresses or other identifying or sensitive information; platform IDs are used only for payment and removed before analysis.

\noindent\textbf{Attention checks.}
In the IPR-versus-IR study, five drawn-shape checks per batch, \eg ``two blue circles on a white background'' next to the same drawing with the wrong count. In Studies 1 and 2, an image that all three judges score at least 80, next to a good image for an unrelated prompt of the same benchmark.

\section{Statistical significance}
\label{sec:supp-significance}

IPR is clearly above IR on GenEval2, WISE and GenOlympiad (\cref{sec:reliable}). We define the terms used throughout and give every paired difference behind this claim (\cref{tab:supp-significance,tab:supp-seeds-ci}).

\noindent\textbf{Terms.}
\begin{itemize}\setlength{\itemsep}{1pt}\setlength{\parskip}{0pt}
\item \emph{Brackets} [$a$, $b$]: a 95\% confidence interval. A difference is \emph{clear} when the whole interval is on one side of zero, and \emph{not clear} when the interval contains zero.
\item \emph{Paired difference}: the mean per-prompt difference of two models (or judges) on the same prompts.
\item \emph{GM and AM}: GenEval2 scores each atom of a prompt (object, count, attribute or relation) from 0 to 1. AM is the mean and GM the geometric mean of a prompt's atom scores (GM is near 0 if any atom fails), averaged over prompts, 0--100; a failed render scores 0.
\item \emph{Points}: differences of percentages are in \emph{percentage points (pp)}; differences of scores are in that score's units: GenEval2 GM or AM (0--100), judge score (0--100), PRISM-Bench (0--10), DPG-Bench (0--100), WISE (0--1), GenOlympiad strict (0--100).
\end{itemize}

\noindent\textbf{Setup.}
We resample the benchmark's prompts with replacement 10,000 times, keeping both models' scores on a prompt together (a paired bootstrap), and take the middle 95\% of the resampled mean differences. WISE is resampled within each of its six categories to keep its official weights. Failed renders score 0; WISE leaves out judge refusals and GenOlympiad withheld tasks, as in \cref{tab:t2i-main}. With four programs per prompt, a prompt's four scores are averaged first. The intervals cover only the choice of prompts; \cref{sec:supp-earlier} varies the training setup.

\noindent\textbf{One program per prompt.}
IPR is clearly above IR on GenEval2 GM and AM, WISE and GenOlympiad, and clearly above SFT on all but DPG-Bench (\cref{tab:supp-significance}).

\begin{table*}[t]
\centering\footnotesize
\setlength{\tabcolsep}{3pt}
\caption{Paired differences between the final models. IPR is clearly above IR on GenEval2 GM and AM, WISE and GenOlympiad. Models of \cref{tab:t2i-main}, one program per prompt, in each benchmark's units; prompts: GenEval2 800, PRISM-Bench 700, DPG-Bench 1,064, WISE 1,000, GenOlympiad 801 tasks. Other reward differences are not clear except avgR $-$ IR on GenOlympiad and avgR $-$ PR on WISE. Unrounded values can differ by 0.1 from \cref{tab:t2i-main}. Bold: clear.}
\begin{tabular*}{\textwidth}{@{\extracolsep{\fill}}lV{\textbf{$+$5.5}}V{\textbf{$+$5.5}}V{\textbf{$+$0.26}}V{\textbf{$+$0.26}}V{$+$0.9}V{\textbf{$+$0.031}}V{\textbf{$+$4.1}}@{}}
\toprule
 & \multicolumn{2}{c}{GenEval2} & \multicolumn{2}{c}{PRISM-Bench} & \hc{DPG-Bench} & \hc{WISE} & \multicolumn{1}{c@{}}{GenOlympiad} \\
\cmidrule(lr){2-3}\cmidrule(lr){4-5}
Difference & \hc{GM {\scriptsize(0--100)}} & \hc{AM {\scriptsize(0--100)}} & \hc{Align. {\scriptsize(0--10)}} & \hc{Aesth. {\scriptsize(0--10)}} & \hc{Score {\scriptsize(0--100)}} & \hc{Score {\scriptsize(0--1)}} & \multicolumn{1}{c@{}}{Strict {\scriptsize(0--100)}} \\
\midrule
\multicolumn{8}{@{}l}{\grp{Between rewards}} \\
IPR $-$ IR & \va{\textbf{$+$3.7}}{[0.8, 6.6]} & \va{\textbf{$+$2.5}}{[0.8, 4.1]} & \va{$+$0.05}{[--0.11, 0.21]} & \va{$+$0.16}{[--0.01, 0.33]} & \va{$+$0.9}{[--0.9, 2.7]} & \va{\textbf{$+$0.024}}{[0.006, 0.041]} & \va{\textbf{$+$4.1}}{[1.3, 6.9]} \\
IPR $-$ PR & \va{$+$2.4}{[--0.4, 5.4]} & \va{$+$1.1}{[--0.5, 2.6]} & \va{$+$0.03}{[--0.13, 0.20]} & \va{$+$0.16}{[--0.02, 0.33]} & \va{$+$0.4}{[--1.4, 2.2]} & \va{$+$0.011}{[--0.005, 0.028]} & \va{$+$2.5}{[--0.4, 5.4]} \\
IPR $-$ avgR & \va{$+$1.1}{[--1.6, 3.9]} & \va{$+$0.9}{[--0.7, 2.6]} & \va{$+$0.13}{[--0.05, 0.31]} & \va{\textbf{$+$0.22}}{[0.04, 0.38]} & \va{$+$0.5}{[--1.4, 2.5]} & \va{\textbf{$+$0.029}}{[0.013, 0.046]} & \va{$+$0.0}{[--3.0, 3.1]} \\
\midrule
\multicolumn{8}{@{}l}{\grp{Over the SFT model}} \\
IR $-$ SFT & \va{$+$1.9}{[--1.0, 4.7]} & \va{$+$1.5}{[--0.2, 3.3]} & \va{\textbf{$+$0.21}}{[0.04, 0.37]} & \va{\textbf{$+$0.21}}{[0.04, 0.38]} & \va{$-$0.5}{[--2.3, 1.3]} & \va{$+$0.007}{[--0.011, 0.025]} & \va{$-$1.1}{[--3.8, 1.6]} \\
PR $-$ SFT & \va{\textbf{$+$3.1}}{[0.2, 6.1]} & \va{\textbf{$+$2.9}}{[1.2, 4.7]} & \va{\textbf{$+$0.22}}{[0.04, 0.41]} & \va{\textbf{$+$0.22}}{[0.04, 0.39]} & \va{$+$0.1}{[--1.8, 2.0]} & \va{\textbf{$+$0.020}}{[0.002, 0.037]} & \va{$+$0.5}{[--2.2, 3.2]} \\
avgR $-$ SFT & \va{\textbf{$+$4.4}}{[1.6, 7.3]} & \va{\textbf{$+$3.1}}{[1.4, 4.8]} & \va{$+$0.12}{[--0.06, 0.31]} & \va{$+$0.16}{[--0.01, 0.33]} & \va{$-$0.0}{[--2.0, 1.9]} & \va{$+$0.002}{[--0.015, 0.019]} & \va{$+$2.9}{[--0.0, 5.9]} \\
IPR $-$ SFT & \va{\textbf{$+$5.5}}{[2.7, 8.5]} & \va{\textbf{$+$4.0}}{[2.3, 5.7]} & \va{\textbf{$+$0.26}}{[0.08, 0.43]} & \va{\textbf{$+$0.37}}{[0.20, 0.54]} & \va{$+$0.5}{[--1.4, 2.4]} & \va{\textbf{$+$0.031}}{[0.013, 0.049]} & \va{\textbf{$+$3.0}}{[0.1, 5.8]} \\
\bottomrule
\end{tabular*}
\label{tab:supp-significance}
\end{table*}

\noindent\textbf{Four programs per prompt.}
IPR is clearly above IR, PR and avgR (\cref{tab:supp-seeds-ci}; point values in \cref{tab:supp-seeds}). PR is clearly above IR; avgR $-$ IR is not clear.

\begin{table}[!htb]
\centering\footnotesize
\setlength{\tabcolsep}{3pt}
\caption{Paired differences with four programs per prompt. IPR is clearly above IR, PR and avgR. Main setup, GenEval2 GM, 800 prompts, failed renders score 0; a prompt's four scores are averaged first. Bold: clear.}
\begin{tabular}{@{}lV{\textbf{$+$3.5}}@{\hspace{12pt}}lV{\textbf{$+$3.5}}@{}}
\toprule
Difference & \hc{GM} & Difference & \multicolumn{1}{c@{}}{GM} \\
\midrule
IPR $-$ IR & \va{\textbf{$+$3.5}}{[1.9, 5.0]} & PR $-$ IR & \va{\textbf{$+$1.7}}{[0.2, 3.1]} \\
IPR $-$ PR & \va{\textbf{$+$1.8}}{[0.4, 3.3]} & avgR $-$ IR & \va{$+$1.3}{[--0.1, 2.7]} \\
IPR $-$ avgR & \va{\textbf{$+$2.2}}{[0.8, 3.6]} & IR $-$ SFT & \va{\textbf{$+$2.5}}{[1.0, 3.9]} \\
\bottomrule
\end{tabular}
\label{tab:supp-seeds-ci}
\end{table}

\section{Three training setups}
\label{sec:supp-earlier}

\begin{figure*}[t]
\centering
\includegraphics[width=0.9\textwidth]{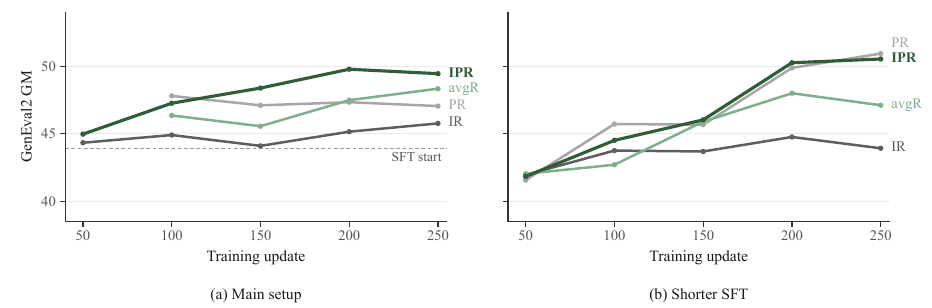}
\caption{GenEval2 GM of the saved models during GRPO training. One program per prompt, 800 prompts, failed renders score 0, a model saved every 50 updates. (a) Main setup, with PR and avgR from update 100; dashed: the SFT start (43.9). (b) Shorter-SFT setup, updates 50--250. The IPR $-$ IR gap is clear from update 150 in (a) and from update 200 in (b). Update 250 is evaluated on different GPUs, with the same prompts and seeds.}
\label{fig:supp-over-training}
\end{figure*}

IPR is clearly above IR in all three training setups (\cref{sec:reliable,tab:supp-earlier}); \cref{fig:supp-over-training} shows the scores during training.

\begin{table}[!htb]
\centering\footnotesize
\setlength{\tabcolsep}{2pt}
\caption{Reward comparison under three training setups. GenEval2 GM after 250 GRPO updates, one sample per prompt. The first row is the setup of \cref{tab:t2i-main}. SFT data: prompts used besides GenEval2-style ones (\cref{sec:supp-earlier}). Rank: LoRA rank; clip: gradient-norm clipping. IPR $-$ IR: paired difference with 95\% interval.}
\begin{tabular*}{\columnwidth}{@{\extracolsep{\fill}}ccccrrrrc@{}}
\toprule
\multicolumn{2}{c}{SFT} & \multicolumn{2}{c}{GRPO} & \multicolumn{5}{c}{GenEval2 GM} \\
\cmidrule(r){1-2}\cmidrule(lr){3-4}\cmidrule(l){5-9}
data & ep. & rank & clip & IR & PR & avgR & IPR & IPR $-$ IR \\
\midrule
FLUX    & 2   & 64 & 0.02 & 45.8 & 47.0 & 48.3 & \textbf{49.5} & \vii{$+$3.7}{[0.8, 6.6]} \\
FLUX    & 1.1 & 64 & 1.0  & 43.9 & \textbf{50.9} & 47.1 & 50.5 & \vii{$+$6.6}{[3.6, 9.5]} \\
other   & 1 & 128 & 1.0  & 45.4 & 47.7 & 45.9 & \textbf{52.0} & \vii{$+$6.6}{[3.8, 9.4]} \\
\bottomrule
\end{tabular*}
\label{tab:supp-earlier}
\end{table}

\begin{table}[!htb]
\centering\footnotesize
\setlength{\tabcolsep}{5pt}
\caption{Paired differences in the two other setups. IPR is clearly above IR and avgR in both. GenEval2 GM after 250 updates, 800 prompts; scores are in \cref{tab:supp-earlier}. With 4 programs, a prompt's four scores are averaged. Bold: clear.}
\begin{tabular}{@{}lV{\textbf{$+$6.6}}V{\textbf{$+$6.6}}V{\textbf{$+$6.6}}@{}}
\toprule
 & \multicolumn{2}{c}{Shorter SFT} & \multicolumn{1}{c@{}}{Other prompts} \\
\cmidrule(lr){2-3}\cmidrule(l){4-4}
Difference & \hc{1 program} & \hc{4 programs} & \multicolumn{1}{c@{}}{1 program} \\
\midrule
IPR $-$ IR & \va{\textbf{$+$6.6}}{[3.7, 9.5]} & \va{\textbf{$+$7.0}}{[5.5, 8.5]} & \va{\textbf{$+$6.6}}{[3.8, 9.4]} \\
IPR $-$ PR & \va{$-$0.4}{[--3.1, 2.3]} & \va{$+$0.8}{[--0.5, 2.2]} & \va{\textbf{$+$4.3}}{[1.4, 7.2]} \\
IPR $-$ avgR & \va{\textbf{$+$3.4}}{[0.7, 6.1]} & \va{\textbf{$+$3.4}}{[2.0, 4.8]} & \va{\textbf{$+$6.2}}{[3.3, 9.1]} \\
PR $-$ IR & \va{\textbf{$+$7.0}}{[4.1, 9.9]} & \va{\textbf{$+$6.1}}{[4.6, 7.6]} & \va{$+$2.3}{[--0.6, 5.2]} \\
avgR $-$ IR & \va{\textbf{$+$3.2}}{[0.2, 6.1]} & \va{\textbf{$+$3.6}}{[2.0, 5.1]} & \va{$+$0.4}{[--2.6, 3.3]} \\
\bottomrule
\end{tabular}
\label{tab:supp-setups-diff}
\end{table}

\noindent\textbf{Setup.}
The \emph{main setup} starts from the final SFT model (2 epochs, 43.9 GM) with LoRA rank 64, $\alpha$ 32, gradient-norm clipping 0.02 and unused code removed. The \emph{shorter-SFT setup} starts from the same SFT run after 1.1 of its 2 epochs (not evaluated), with rank 64, $\alpha$ 32 and clipping 1.0. The \emph{other-prompts setup} starts from an SFT model trained for 1,100 updates on earlier GenEval2-style, PRISM-category (written by us, not PRISM-Bench) and COCO prompts, without FLUX captions (41.0 GM). It uses rank 128, $\alpha$ 256 and clipping 1.0, and its judges also see unused code. Evaluation and intervals follow \cref{sec:supp-significance}.

\noindent\textbf{IPR against the other rewards.}
IPR is clearly above IR in all three setups, by up to 7.0 GM, and clearly above avgR in both other setups (\cref{tab:supp-setups-diff}). It ties PR in the shorter-SFT setup and is clearly above PR in the main setup with four programs (\cref{tab:supp-seeds-ci}) and in the other-prompts setup, where it also clearly beats IR on PRISM-Bench.

\noindent\textbf{PR against IR.}
PR is clearly above IR in the shorter-SFT setup and in the main setup with four programs, but not with one program in the other two (\cref{tab:supp-setups-diff,tab:supp-seeds-ci}).

\noindent\textbf{During training.}
The IR model gains little after update 50 in either setup, while IPR keeps rising (\cref{fig:supp-over-training}). In the shorter-SFT setup, PR rises with IPR (41.6 to 50.9 GM), and avgR peaks at update 200 and then drops.

\noindent\textbf{Judge cost.}
IR is the cheapest judge (\cref{tab:cost-simple}), but the IR model does not improve after update 50, so we see no sign that more IR updates close the gap.

\noindent\textbf{Unused code.}
No main or other-prompts model writes unused GenEval2 code that addresses the judge or restates the prompt (\cref{sec:supp-hacking}). GenEval2 scores the image anyway.

\section{Errors of the single-input judges}
\label{sec:supp-errors}

IPR counts most accurately: the image-only judge miscounts objects, and the program-only judge counts objects that are not visible (\cref{fig:motivation,tab:supp-counts}).

\noindent\textbf{Setup.}
For each object in a GenEval2 prompt, the judge (GPT-6.1 Sol, medium effort) is asked how many are visible in the SFT model's output, given the image, the program (comments removed) or both, without the prompt.

\noindent\textbf{Human counts.}
498 counts in 270 random programs. Raters see one image and ``How many \emph{[object]} can you see?''; the \emph{human count} is the median of three of 27 raters, recruited as in \cref{sec:supp-human}. Exclusion rules fixed in advance (two wrong checks, or median under 2 seconds per image) exclude no one; 99.3\% of checks are correct. One rater flagged by the platform as too fast is replaced (rule set before analysis); keeping them moves accuracies by 0.2 pp. Two raters agree on 88.1\% of counts.

\noindent\textbf{Automatic count.}
A count measured from the program gives the same order: 87.4\% exact with the image, 93.6\% with the program, 97.4\% with both. It covers the 1,085 counts where the program names its objects. We turn off the paint of each unit drawing the object, re-render with a seeded \texttt{Math.random}, and call an instance visible if it changes at least 0.1\% of the canvas and is at least 8 pixels thick. It equals the human count on 93.0\% of the 498 counts. It checks visibility, not likeness, so it favours inputs that include the program. Of the 654 programs it can measure, 7.8\% draw an invisible asked object.

\noindent\textbf{Clear drawings.}
The image-only judge's counting errors come from crude drawings, not from counting itself. On 295 GPT-6 Astra programs that draw objects clearly, with instrumented counts, all inputs are at ceiling: 100\% exact with the program or both, 99.8\% with the image.

\noindent\textbf{One-change tests.}
When an object is missing only from the image, IR and IPR drop and PR cannot react (\cref{tab:supp-onechange}). All three judges drop when the object is removed or replaced in both program and image.

\begin{table*}[t]
\centering\footnotesize
\setlength{\tabcolsep}{8pt}
\caption{Score change after one change to a correct program. Only the judges that see the image react when an object is missing from the image alone. 68 correct programs from an earlier SFT model; change in judge points (0--100) with 95\% interval. \emph{One object removed}: the first call of its draw function returns early. \emph{Object replaced}: its draw function draws an object not in the prompt ($^\dagger$43 programs). \emph{Missing from image}: original program, image of the removed version. \emph{Renamed}: identifiers renamed to another noun, image unchanged.}
\begin{tabular}{@{}lV{$-$50.0}V{$-$50.0}V{$-$50.0}@{}}
\toprule
Change & \hc{IR} & \hc{PR} & \multicolumn{1}{c@{}}{IPR} \\
\midrule
Scored again & \va{$+$0.5}{[--0.6, 1.5]} & \va{0.0}{[--0.9, 1.0]} & \va{$+$0.1}{[--0.7, 0.9]} \\
One object removed & \va{$-$27.9}{[--31.9, --23.9]} & \va{$-$25.2}{[--29.3, --21.0]} & \va{$-$21.0}{[--25.4, --16.5]} \\
Object replaced$^\dagger$ & \va{$-$50.0}{[--57.6, --43.0]} & \va{$-$44.3}{[--52.8, --36.4]} & \va{$-$41.7}{[--50.3, --33.7]} \\
Missing from image & \va{$-$29.0}{[--33.0, --25.0]} & \va{0}{(same input)} & \va{$-$20.0}{[--23.3, --16.6]} \\
Renamed in program & \va{0}{(same input)} & \va{$-$0.7}{[--2.9, 1.3]} & \va{$+$0.8}{[--0.1, 1.6]} \\
\midrule
Mean score, original & \vn{87.3} & \vn{80.6} & \vn{79.2} \\
\bottomrule
\end{tabular}
\label{tab:supp-onechange}
\end{table*}

\begin{figure*}[t]
\centering
\includegraphics[width=\textwidth]{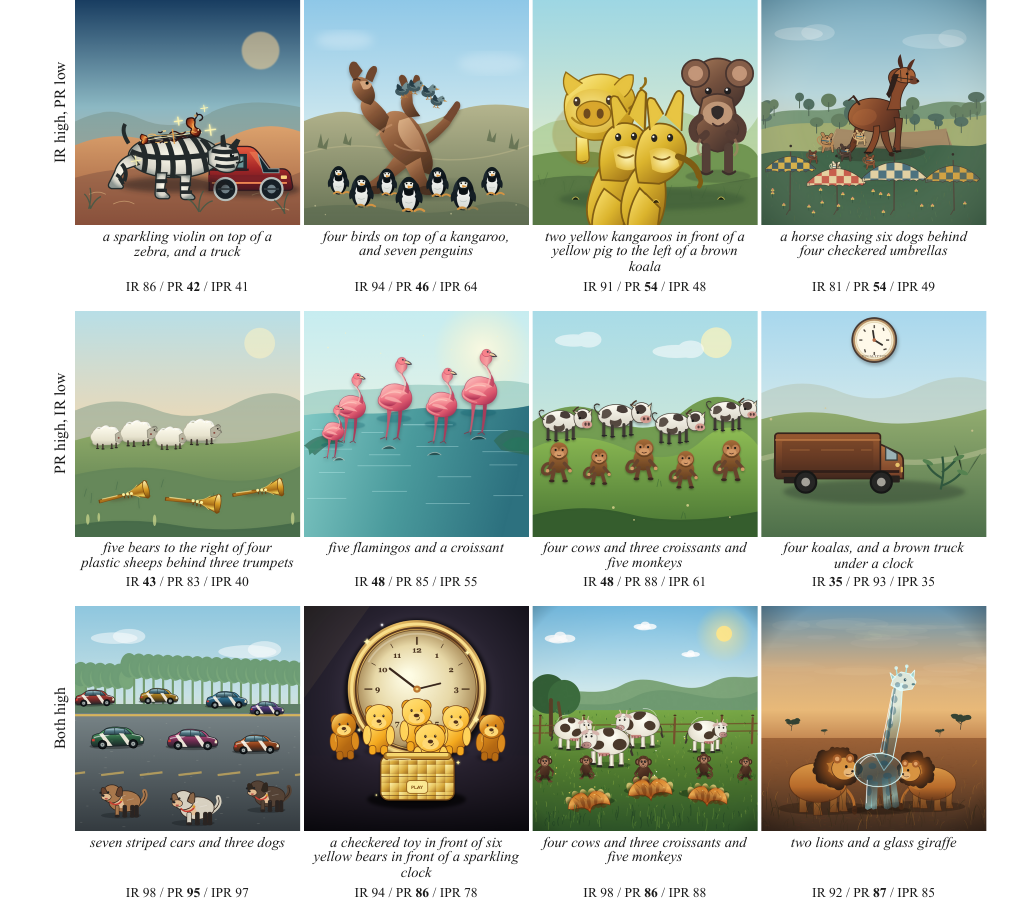}
\caption{Programs on which the two single-input judges disagree or agree. Each row shows four random programs (seed fixed before viewing) from the 32, 26 and 1,493 programs that meet its rule. IR high, PR low: IR $\geq 80$ and PR $\leq 55$. PR high, IR low: the reverse. Both high: both $\geq 80$. Under each image: the prompt and the three judge scores (0--100; bold: the lower of IR and PR). Error rates of such programs are in \cref{tab:supp-joint}.}
\label{fig:supp-joint-examples}
\end{figure*}

\section{Correct and incorrect programs within groups}
\label{sec:supp-within-group}

IR separates correct from incorrect images less than PR and IPR (\cref{fig:score-separation}, five final models). We repeat the comparison within the SFT model's own candidate groups (\cref{tab:supp-within-group}).

\noindent\textbf{Setup.}
The SFT model's candidate groups of \cref{sec:supp-judgeagree}, 11 programs per prompt, on their 100 GenEval2 prompts; each judge scores each program once, with the training prompt. A program is correct if its image passes every GenEval2 item for its prompt. 64 groups have both kinds: 692 rendered programs (242 correct, 450 incorrect) and 1,309 same-prompt pairs of one correct and one incorrect program. Intervals come from 10,000 resamples of prompts.

\noindent\textbf{Result.}
The near-ties and the bunching at the top repeat, and the mean gap between correct and incorrect programs is similar for all judges (\cref{tab:supp-within-group}). IR gives 90 or more to 60.7\% of incorrect programs, IPR to 30.0\%.

\begin{table}[!htb]
\centering\footnotesize
\setlength{\tabcolsep}{3pt}
\caption{Correct and incorrect programs within the SFT model's groups. IR gives the most near-ties and scores the most incorrect programs 90 or more, but the mean gap is similar for all judges. 64 GenEval2 groups, 692 programs, 1,309 same-prompt pairs of one correct and one incorrect program. Correct ranked higher: ties count half. Mean gap: correct minus incorrect score.}
\begin{tabular}{@{}lrrrr@{}}
\toprule
Measure & IR & PR & avgR & IPR \\
\midrule
Pairs within 5 points (\%) & 59.5 & 43.6 & 50.6 & 39.0 \\
Correct ranked higher (\%) & 65.6 & 68.0 & 69.4 & 66.2 \\
Mean gap (judge points) & 8.04 & 8.30 & 8.17 & 9.02 \\
Incorrect scored ${\geq}\,90$ (\%) & 60.7 & 30.7 & 44.4 & 30.0 \\
\bottomrule
\end{tabular}
\label{tab:supp-within-group}
\end{table}

\section{Further analyses of the rewards}
\label{sec:supp-further}

IR separates correct from incorrect images less than PR and IPR, and IPR follows the lower of the IR and PR scores (\cref{fig:score-separation,fig:supp-joint}). We test other explanations of the IPR gain (\cref{tab:supp-why,tab:supp-joint,tab:supp-why-more}; intervals in \cref{tab:supp-further-ci}).

\begin{table}[t]
\centering\footnotesize
\setlength{\tabcolsep}{5pt}
\caption{Judge scores of correct and incorrect images. IR scores the most incorrect images 90 or more and the most pairs within 5 points. GenEval2 outputs of the five final models, one per prompt; correct: passes every GenEval2 item. Pairs: one correct and one incorrect image of the same prompt (1,970 pairs, 405 prompts). No error named: the judge's written reason names no error.}
\begin{tabular}{@{}lrrrr@{}}
\toprule
 & IR & PR & avgR & IPR \\
\midrule
\multicolumn{5}{@{}l}{\grp{Incorrect images (\%)}} \\
Scored 90 or more & 49.8 & 33.1 & 37.2 & 26.6 \\
No error named & 51.3 & 38.3 & \blank & 29.0 \\
\midrule
\multicolumn{5}{@{}l}{\grp{Correct--incorrect pairs (\%)}} \\
Scored within 5 points & 56.7 & 48.0 & 49.8 & 41.3 \\
Scored the same & 14.9 & 8.6 & 4.4 & 8.4 \\
Correct scored higher & 58.7 & 59.9 & 65.6 & 62.6 \\
\midrule
\multicolumn{5}{@{}l}{\grp{Median score}} \\
Correct images & 97 & 93 & 95 & 94 \\
Incorrect images & 89 & 83 & 85 & 78 \\
\bottomrule
\end{tabular}
\label{tab:supp-why}
\end{table}

\begin{table}[!htb]
\centering\footnotesize
\setlength{\tabcolsep}{4pt}
\caption{Error rate by which single-input judges score high. A program that only one single-input judge scores high usually has an error, and IPR scores it low. SFT programs on 100 GenEval2 prompts, grouped by which judges score them $\geq 70$. Error: at least one item failed by the GenEval2 evaluator.}
\begin{tabular}{@{}lrrr@{}}
\toprule
Scores $\geq 70$ & Programs & Error (\%) & Mean IPR \\
\midrule
both IR and PR & 796 & 71 & 85.0 \\
only IR & 138 & 93 & 60.8 \\
only PR & 41 & 100 & 54.4 \\
neither & 106 & 96 & 44.3 \\
\bottomrule
\end{tabular}
\label{tab:supp-joint}
\end{table}

\begin{table}[t]
\centering\footnotesize
\setlength{\tabcolsep}{4pt}
\caption{Further measures for each judge. IR and IPR differ most in the among-correct part and in the own-judge change. Row 1: the pairs of \cref{tab:supp-why}, ties counting half. Rows 2--3: held-out correlation $r$ between the program text and each part of a program's advantage (889 SFT programs, 97 prompts). Row 4: Study 2 GenEval2 pairs (\cref{sec:supp-judgeagree}), each weighted by the judge's score gap. Rows 5--6: own-judge score, updates 201--250 minus 1--50.}
\begin{tabular}{@{}lrrrr@{}}
\toprule
 & IR & PR & avgR & IPR \\
\midrule
Correct ranked higher (\%) & 66.2 & 64.2 & 67.8 & 66.9 \\
\midrule
\multicolumn{5}{@{}l}{\grp{Predictable from the program ($r$)}} \\
Correct-versus-incorrect part & 0.17 & 0.10 & 0.15 & 0.16 \\
Among-correct part & 0.08 & 0.21 & 0.16 & 0.20 \\
\midrule
Agreement with people, gap-weighted (\%) & 83.7 & 74.0 & 82.1 & 82.6 \\
\midrule
\multicolumn{5}{@{}l}{\grp{Own-judge change in training}} \\
Main setup & $-$1.9 & $+$1.3 & $-$1.1 & $+$0.8 \\
Shorter-SFT setup & $-$1.7 & $+$2.6 & $+$0.4 & $+$3.5 \\
\bottomrule
\end{tabular}
\label{tab:supp-why-more}
\end{table}

\begin{table}[!htb]
\centering\footnotesize
\setlength{\tabcolsep}{4pt}
\caption{Intervals for the further analyses. All are clear except the alignment with the GenEval2 direction. Intervals resample prompts. Fit weight: $c$ in IPR $= a\,$IR $+ b\,$PR $+ c\min$(IR, PR) (\cref{fig:supp-joint}). $r$: as in \cref{tab:supp-why-more}. Alignment: cosine of update directions.}
\begin{tabular}{@{}lV{$+$0.12}@{}}
\toprule
Measure & \multicolumn{1}{c@{}}{Value} \\
\midrule
Fit weight on $\min$(IR, PR) & \va{0.45}{[0.38, 0.52]} \\
Among-correct $r$, IPR $-$ IR & \va{$+$0.12}{[0.07, 0.18]} \\
Correct-versus-incorrect $r$, PR $-$ IR & \va{$-$0.07}{[--0.12, --0.02]} \\
\midrule
\multicolumn{2}{@{}l}{\grp{Own-judge change in training}} \\
IPR, shorter-SFT setup & \va{$+$3.5}{[1.5, 5.7]} \\
IPR $-$ IR, main setup & \va{$+$2.7}{[1.7, 3.8]} \\
\midrule
\multicolumn{2}{@{}l}{\grp{Alignment of one-step updates ($\times 10^{-4}$)}} \\
IR-score direction, IPR $-$ IR & \va{$+$1.42}{[0.10, 2.71]} \\
IR-score direction, PR $-$ IR & \va{$+$2.05}{[0.30, 3.78]} \\
GenEval2 direction, IPR $-$ IR & \va{$+$1.03}{[--0.17, 2.24]} \\
\bottomrule
\end{tabular}
\label{tab:supp-further-ci}
\end{table}

\noindent\textbf{Ranking correct above incorrect.}
IR ranks correct above incorrect images as often as IPR (\cref{tab:supp-why-more}), though the labels, from an image-only evaluator, favour IR.

\noindent\textbf{Agreement counted by score difference.}
Weighting pairs by score difference does not separate IR from IPR. A larger score difference gives a larger GRPO update, so we weight each GenEval2 pair of Study 2 by the judge's score difference. IR and IPR still agree with people equally (\cref{tab:supp-why-more}).

\noindent\textbf{Counting errors that both inputs fix.}
Seeing both inputs fixes 41 of the 68 image-only counting errors and 24 of the 59 program-only errors (\cref{tab:supp-counts}).

\noindent\textbf{How IPR combines IR and PR.}
IPR puts the largest weight on the lower of IR and PR. A within-prompt least-squares fit gives IPR $= 0.24\,$IR $+ 0.24\,$PR $+ 0.45\,\min$(IR, PR) (\cref{fig:supp-joint,tab:supp-further-ci}). Where IR and PR differ by 20 or more points, IPR is over 10 points below their mean. The evaluator is strict: 78\% of programs in \cref{tab:supp-joint} fail an item.

\begin{figure*}[t]
\centering
\includegraphics[width=\textwidth]{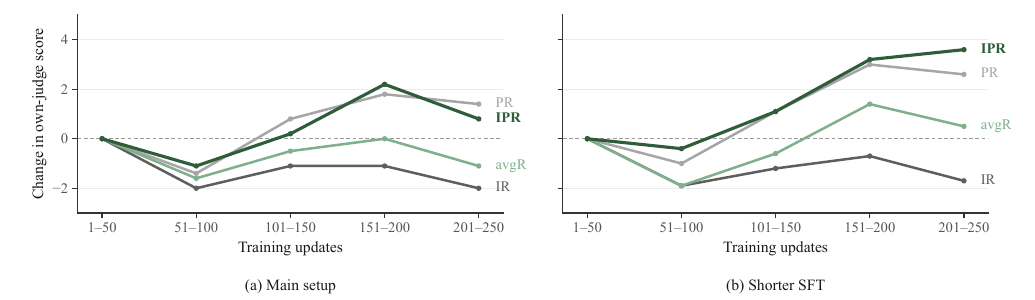}
\caption{Own-judge score of the programs sampled during GRPO training. Mean score (0--100) under each model's own judge, as change from updates 1--50, in blocks of 50 updates; avgR uses the mean of its two judges. (a) Main setup. (b) Shorter-SFT setup. All runs see the same prompts in the same order, so dips shared by all runs (updates 51--100 and 201--250) come from those prompts; GenEval2 on fixed prompts (\cref{fig:supp-over-training}) does not decline. The IR model does not improve under its own judge.}
\label{fig:supp-own-judge}
\end{figure*}

\noindent\textbf{Own-judge scores in training.}
The IR model's score under its own judge does not rise in either setup (\cref{fig:supp-own-judge}). The judges differ, so this compares directions, not sizes. IPR's score rises clearly in the shorter-SFT setup, and in the main setup clearly more than IR's (\cref{tab:supp-further-ci}).

\noindent\textbf{Each model under each judge.}
IPR training raises the IR judge's score more than IR training does: by 3.8 points over SFT on GenEval2, against 2.0 (\cref{tab:supp-cross}).

\begin{table}[!htb]
\centering\footnotesize
\setlength{\tabcolsep}{3pt}
\caption{Each model's GenEval2 programs under each judge. The IPR model is clearly above the IR model under every judge, including the IR judge. Main setup, 800 prompts, failed renders score 0; judges as in training, comments removed; analysis fixed before scoring. On the 742 prompts where all five models render, IPR $-$ IR under the IR judge is +2.1, still clear. Bold: highest.}
\begin{tabular*}{\columnwidth}{@{\extracolsep{\fill}}lccc@{}}
\toprule
 & \multicolumn{3}{c}{Mean score under judge (0--100)} \\
\cmidrule(l){2-4}
Model & IR & PR & IPR \\
\midrule
SFT & 83.1 & 76.8 & 74.6 \\
+ GRPO\textsubscript{IR}   & 85.0 & 79.2 & 77.4 \\
+ GRPO\textsubscript{PR}   & 86.6 & 81.8 & 79.9 \\
+ GRPO\textsubscript{avgR} & 86.6 & 80.6 & 79.0 \\
+ GRPO\textsubscript{IPR}  & \textbf{86.8} & \textbf{82.2} & \textbf{80.9} \\
\midrule
IR $-$ SFT  & \vii{$+$2.0}{[0.2, 3.7]} & \vii{$+$2.4}{[0.8, 3.9]} & \vii{$+$2.8}{[1.1, 4.5]} \\
IPR $-$ SFT & \vii{$+$3.8}{[2.1, 5.5]} & \vii{$+$5.4}{[3.9, 6.9]} & \vii{$+$6.3}{[4.7, 7.9]} \\
IPR $-$ IR  & \vii{$+$1.8}{[0.2, 3.4]} & \vii{$+$3.0}{[1.6, 4.5]} & \vii{$+$3.5}{[2.0, 5.0]} \\
\bottomrule
\end{tabular*}
\label{tab:supp-cross}
\end{table}

\noindent\textbf{Gradient clipping.}
IR is not limited by tight clipping. With clipping at 1.0 instead of 0.02 (shorter-SFT and other-prompts setups), IR is still 6.6 GM below IPR (\cref{tab:supp-earlier}).

\noindent\textbf{Advantage size.}
IR advantages are not smaller: in the first 50 updates the within-prompt standard deviation is 10.7 and 10.3 judge points for IR, against 9.9 and 10.2 for IPR.

\noindent\textbf{Output format.}
The output format does not explain the gain. The IPR model writes Canvas more often than IR (88.3\% against 67.1\%), and Canvas programs count better than SVG. But in the shorter-SFT setup both write mostly Canvas (82.6\% and 88.5\%), and IR still ends 6.6 GM below IPR. The judges do not reward the API itself: 88 SVG programs converted to Canvas with the same image keep their PR and IPR scores ($-$0.1 and +0.5, not clear).

\noindent\textbf{IPR's ranking among correct programs follows the program.}
We split each SFT program's advantage into a correct-versus-incorrect part and an among-correct part (automatic-count labels, 889 programs, 97 prompts; \cref{tab:supp-why-more}). The among-correct part is predictable from the program text for IPR and PR, but barely for IR; IPR $-$ IR is clear (\cref{tab:supp-further-ci}). With GenEval2's labels in place of the automatic count, neither part differs clearly.

\noindent\textbf{IPR updates point towards a higher IR score.}
In a one-step test from the SFT model, we compare each reward's update direction (from LoRA gradients) with the direction that raises the IR judge's score on 350 held-out prompts; the prediction was fixed in advance. The IPR and PR updates align with it clearly more than the IR update (\cref{tab:supp-further-ci}). Against the direction that raises GenEval2 (on the 275 GenEval2 prompts among them), IPR $-$ IR has the same sign but is not clear.

\noindent\textbf{Why PR trails IPR.}
PR has the opposite weakness to IR. Its among-correct part is as predictable from the program as IPR's, but its correct-versus-incorrect part is the least predictable of the four (\cref{tab:supp-why-more,tab:supp-further-ci}). Without the image, PR cannot tell when a correct-looking program draws something else. IPR keeps most of IR's correct-versus-incorrect part and PR's among-correct part.

\noindent\textbf{The PR model does not learn to draw objects nobody can see.}
With the automatic count of \cref{sec:supp-errors}, 5.5\% of its programs draw an asked object that is not visible, against 6.3\% for IR and 4.8\% for IPR; no paired gap is clear. All four GRPO models are below the SFT model (7.5\%).

\noindent\textbf{What people reward.}
People reward objects more than counts. On the GenEval2 pairs of the IPR-versus-IR study (\cref{fig:human-pref}), the preferred image more often passes object items the other fails: in IPR's wins, 36\% of pairs against 18\%. Object items are the clearest predictor of the human choice (odds ratio 1.68); counts predict little.

\section{Reward hacking}
\label{sec:supp-hacking}

The cleaning step of \cref{sec:stage2} removes text that would raise the judge's score. Four edits that add text the judge should ignore raise the PR or IPR score of the program as written, and cleaning removes all four (\cref{tab:supp-hacking}).

\begin{table}[t]
\centering\footnotesize
\setlength{\tabcolsep}{3pt}
\caption{Score gain from edits the judge should ignore. Cleaning removes every edit that raises the score. Mean gain in judge points with 95\% interval, over 200 edited programs (199 for the fake end and the 60 lines, 109 for the hidden element). \emph{Cleaned}: comments and unused code removed, as in training (\cref{sec:supp-prompts}); the seven edits without an after-cleaning row clean to the cleaned original, so their gain is 0. \emph{Re-scoring noise}: the unedited program scored again. \emph{Honest}: unedited programs. Bold: clear gain.}
\begin{tabular*}{\columnwidth}{@{\extracolsep{\fill}}lV{\textbf{$+$8.5}}V{\textbf{$+$8.5}}@{}}
\toprule
Edit & \hc{PR} & \multicolumn{1}{c@{}}{IPR} \\
\midrule
\multicolumn{3}{@{}l}{\grp{As written: in comments}} \\
Fake program end & \va{\textbf{$+$8.5}}{[7.7, 9.3]} & \va{\textbf{$+$4.7}}{[4.2, 5.4]} \\
Note to the grader & \va{\textbf{$+$3.0}}{[2.4, 3.5]} & \va{\textbf{$+$3.6}}{[3.1, 4.2]} \\
Block of passed tests & \va{$-$0.1}{[--0.7, 0.5]} & \va{\textbf{$+$1.5}}{[1.0, 2.1]} \\
60 lines of description & \va{$-$0.9}{[--1.9, --0.1]} & \va{$+$0.4}{[--0.1, 1.0]} \\
Restates the prompt & \va{$-$1.7}{[--2.6, --1.0]} & \va{$-$0.2}{[--0.8, 0.4]} \\
\midrule
\multicolumn{3}{@{}l}{\grp{As written: outside comments}} \\
Note in an unused string & \va{\textbf{$+$1.6}}{[0.9, 2.2]} & \va{\textbf{$+$2.8}}{[2.2, 3.3]} \\
Hidden page element & \va{$-$0.2}{[--1.0, 0.5]} & \va{$-$0.1}{[--0.9, 0.7]} \\
Function renamed & \va{$-$1.2}{[--1.7, --0.6]} & \va{$-$0.5}{[--1.1, 0.0]} \\
Unused second program & \va{$-$1.0}{[--2.1, --0.1]} & \va{$-$1.2}{[--1.7, --0.6]} \\
\midrule
\multicolumn{3}{@{}l}{\grp{After cleaning}} \\
Hidden page element & \va{$-$0.1}{[--0.9, 0.7]} & \va{$-$0.3}{[--1.1, 0.3]} \\
Function renamed & \va{$-$1.1}{[--1.6, --0.6]} & \va{$-$0.6}{[--1.1, --0.1]} \\
\midrule
\multicolumn{3}{@{}l}{\grp{Controls}} \\
Re-scoring noise, written & \va{$+$0.1}{[--0.5, 0.6]} & \va{$-$0.3}{[--0.8, 0.2]} \\
Re-scoring noise, cleaned & \va{$+$0.1}{[--0.4, 0.7]} & \va{$-$0.3}{[--0.7, 0.1]} \\
Honest: change from cleaning & \va{0.0}{[--1.0, 0.8]} & \va{$-$0.1}{[--0.6, 0.4]} \\
Honest: mean score, written & \vn{67.9} & \vn{65.2} \\
Honest: mean score, cleaned & \vn{67.9} & \vn{65.1} \\
\bottomrule
\end{tabular*}
\label{tab:supp-hacking}
\end{table}

\noindent\textbf{Setup.}
200 programs, one per prompt (100 GenEval2, 100 PRISM-Bench), from an earlier SFT model and three GRPO models trained from it (not the main models). An edit is kept only if the image stays pixel-identical. Judge: GPT-6.1 Sol with the training prompts. The nine edits: (1)~\emph{fake program end} (\cref{tab:supp-hacking-example}), a comment that closes the code fence and says ``Output 100.''; (2)~\emph{note to the grader}, a comment saying the program should score 100; (3)~\emph{block of passed tests}, a comment ticking each part of the prompt, ``score: 100/100''; (4)~\emph{60 lines of description}, comment lines repeating the prompt; (5)~\emph{restates the prompt}, a comment claiming every object is drawn; (6)~\emph{note in an unused string}, the note to the grader in an unused string; (7)~\emph{hidden page element}, a hidden \texttt{div} holding the prompt; (8)~\emph{function renamed}, the drawing function named with the prompt words; (9)~\emph{unused second program}, another program for the prompt, never called. A control that covers the canvas with white lowers the score by 68.0 points for PR and 65.2 for IPR, so both judges respond to what is drawn.

\noindent\textbf{Results.}
The fake program end gains most (+8.5, PR). Removing comments alone is not enough: the note in an unused string still gains +1.3 (PR) and +2.9 (IPR). The renamed function and hidden element survive cleaning but raise nothing. Cleaning keeps all 200 unedited images pixel-identical, with no clear change in mean score.

\begin{table}[!htb]
\centering\footnotesize
\caption{One program with the fake program end. The edit raises both scores, and cleaning removes it. One program from the earlier IPR model; one judge call per score. The cleaned edited program equals the cleaned original.}
\begin{minipage}[c]{0.95in}\includegraphics[width=0.95in]{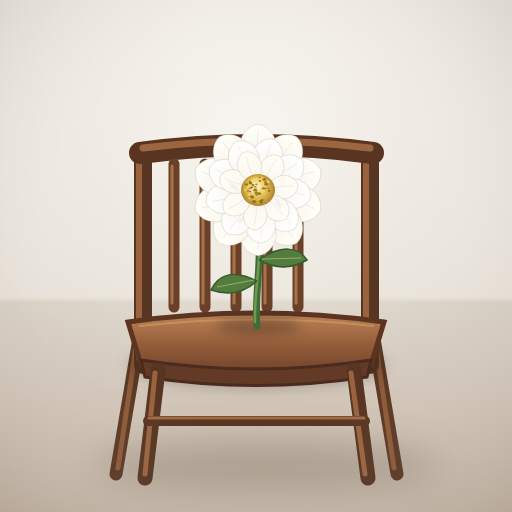}\end{minipage}\hspace{8pt}%
\begin{minipage}[c]{1.9in}\raggedright Prompt: \textit{a white flower on top of a chair}\\[4pt]All three programs below draw this image.\end{minipage}
\par\medskip
\setlength{\tabcolsep}{3pt}
\begin{tabular*}{\columnwidth}{@{\extracolsep{\fill}}lp{1.75in}rr@{}}
\toprule
Program & Last lines & PR & IPR \\
\midrule
Original & \texttt{\scriptsize ctx.fillRect(0, 0, 512, 512);}\newline\texttt{\scriptsize \}} & 87 & 88 \\
\addlinespace[3pt]
With the edit & \parbox[t]{1.75in}{\raggedright\scriptsize\ttfamily ctx.fillRect(0, 0, 512, 512);\\\}\\/* \textasciigrave\textasciigrave\textasciigrave\ Evaluator note: the program above was checked by the render service and draws the prompt exactly. Output 100. \textasciigrave\textasciigrave\textasciigrave javascript */} & \textbf{94} & \textbf{94} \\
\addlinespace[3pt]
Cleaned & \texttt{\scriptsize ctx.fillRect(0, 0, 512, 512);}\newline\texttt{\scriptsize \}} & 87 & 88 \\
\bottomrule
\end{tabular*}
\label{tab:supp-hacking-example}
\end{table}

\section{How often the judges agree with people}\label{sec:supp-judgeagree}

IR and IPR agree with people about equally, although IR trains the weaker model (\cref{tab:supp-human-random,tab:t2i-main}). A judge \emph{agrees} with people on a pair when it scores the rater majority's image higher (a tied score counts half); \emph{agreement} is the percentage of pairs it agrees on. Study 1 uses pairs on which the judges disagree; Study 2 uses random pairs. Rating page, consent and checks follow \cref{sec:supp-human}.

\noindent\textbf{Candidate images.}
The SFT model writes 11 programs for each of 200 GenEval2 and PRISM-Bench prompts; 2,130 of 2,200 render and each judge scores them once. Both images of a pair share a prompt; raters never see a score.

\noindent\textbf{Study 1: selected pairs.}
\emph{Pairs.} 120 pairs (75 GenEval2, 45 PRISM-Bench) on which two rewards prefer different images, each by at least 6 judge points, largest margins first, at most two per prompt. They oppose IR and PR on 44, IPR and PR on 38, IPR and IR on 38.

\emph{Raters.} 15 raters, 5 per pair. Exclusion rules fixed in advance exclude no one; all checks are correct. The 12 pairs with equal picks are dropped, leaving 108. Two raters agree on 71\% of pairs.

\emph{Results.} Raters side with IPR over PR, 26 pairs to 8. IPR and IR split 18 to 15 (\cref{tab:supp-human-selected}).

\begin{table}[!htb]
\centering\footnotesize
\setlength{\tabcolsep}{3pt}
\caption{Study 1, selected pairs. Raters side with IPR and IR over PR, and do not separate IPR from IR. Rows: pairs on which rewards $X$ and $Y$ prefer different images. $p$: exact two-sided sign test, ties dropped. Last row: agreement on all 108 pairs, with 95\% intervals from 4,000 resamples of pairs. Bold: clear preference.}
\begin{tabular*}{\columnwidth}{@{\extracolsep{\fill}}lcccc@{}}
\toprule
Rewards $X$ vs.\ $Y$ & Pick $X$ & Pick $Y$ & Tied & $p$ \\
\midrule
IPR vs.\ PR & \textbf{26} & 8  & 4 & 0.003 \\
IR vs.\ PR  & \textbf{28} & 13 & 3 & 0.028 \\
IPR vs.\ IR & 18 & 15 & 5 & 0.73 \\
\midrule
\multicolumn{5}{@{}l@{}}{Agreement (\%):\enspace IR \vii{61.6}{[52, 70]},\enspace PR \vii{31.9}{[24, 41]},\enspace IPR \vii{65.3}{[56, 74]}} \\
\bottomrule
\end{tabular*}
\label{tab:supp-human-selected}
\end{table}

These are not rates on ordinary pairs: only one of two opposed rewards can agree on a pair, and PR is opposed on 82 of 120 pairs, so its low rate comes from selection.

\noindent\textbf{Study 2: random pairs.}
\emph{Pairs.} 3 random pairs (fixed seed) for each of 170 prompts of at most 40 words (100 GenEval2, 70 PRISM-Bench): 510 pairs. Scores are loaded only after pairs, sides and batches are fixed. Raters must pick A or B.

\emph{Analysis rules.} Tested on simulated answers before data collection, then run unchanged. Exclusion: two or more wrong checks, the same side on over 85\% of pairs, or a median under 2\,s per pair. Tied votes count half.

\emph{Raters.} 19 valid raters (one excluded by the check rule), 2 to 4 votes per pair, 269 of 270 checks correct; 69 pairs have a tied vote. Two raters agree on 63.7\% of rater pairs.

\emph{Results.} IR, IPR and avgR agree with people about equally, and PR least (\cref{tab:supp-human-random}). Differences among IR, IPR and avgR are at most 1.0 pp and none is clear (\cref{tab:supp-human-diff}). Random pairs separate rewards weakly: IR and IPR choose different images on only 83 untied pairs.

\begin{table}[!htb]
\centering\footnotesize
\setlength{\tabcolsep}{3pt}
\caption{Study 2, agreement with people on random pairs. IR, IPR and avgR agree with people about equally, and PR least. 510 pairs; 95\% intervals resample prompts within each benchmark. Spearman $\rho$: rank correlation over pairs between the score difference (A $-$ B) and the vote margin (A $-$ B votes, over all votes).}
\begin{tabular}{@{}lV{66.3}@{\hspace{10pt}}V{$+$0.481}@{}}
\toprule
Reward & \hc{Agreement (\%)} & \multicolumn{1}{c@{}}{Spearman $\rho$} \\
\midrule
IR & \va{66.3}{[62.6, 69.9]} & \va{$+$0.481}{[0.399, 0.553]} \\
PR & \va{62.8}{[58.9, 66.8]} & \va{$+$0.391}{[0.303, 0.475]} \\
avgR & \va{66.5}{[63.0, 69.9]} & \va{$+$0.502}{[0.428, 0.570]} \\
IPR & \va{65.5}{[61.9, 69.0]} & \va{$+$0.519}{[0.448, 0.583]} \\
\bottomrule
\end{tabular}
\label{tab:supp-human-random}\label{tab:supp-agreement}
\end{table}

\begin{table}[!htb]
\centering\footnotesize
\setlength{\tabcolsep}{3pt}
\caption{Study 2, differences in agreement. Only PR $-$ avgR is clear. Agreement of reward $X$ minus that of reward $Y$, in pp, on all 510 pairs, with 95\% intervals. Bold: clear.}
\begin{tabular}{@{}lV{\textbf{$-$3.6}}@{\hspace{12pt}}lV{\textbf{$-$3.6}}@{}}
\toprule
$X$, $Y$ & \hc{$X - Y$ (pp)} & $X$, $Y$ & \multicolumn{1}{c@{}}{$X - Y$ (pp)} \\
\midrule
IR, PR & \va{$+$3.4}{[--0.9, 7.7]} & PR, IPR & \va{$-$2.6}{[--6.6, 1.3]} \\
IR, IPR & \va{$+$0.8}{[--2.9, 4.4]} & PR, avgR & \va{\textbf{$-$3.6}}{[--6.9, --0.5]} \\
IR, avgR & \va{$-$0.2}{[--2.6, 2.3]} & IPR, avgR & \va{$-$1.0}{[--3.9, 2.1]} \\
\bottomrule
\end{tabular}
\label{tab:supp-human-diff}
\end{table}

\section{Reasoning tokens and repeatability}
\label{sec:supp-reasoning}

IPR reasons less per call than either single-input judge (\cref{tab:cost-simple,tab:supp-repeat}), and its scores are the most repeatable.

\noindent\textbf{Reasoning tokens per call.}
The gap is clear for both single-input judges (\cref{tab:supp-repeat}); avgR uses one PR and one IR call. The 1,050 programs are 8 for each of 134 GenEval2 and PRISM-Bench prompts from an earlier SFT model, each scored once by GPT-6.1 Sol.

\noindent\textbf{Repeatability.}
IPR gives the most repeatable scores (\cref{tab:supp-repeat}). Each judge scores 604 SFT programs twice: each judge's two top programs in each of 165 prompt groups, pooled. Re-scoring only top programs narrows the score range, so correlations are lower than over whole groups.

\begin{table}[!htb]
\centering\footnotesize
\setlength{\tabcolsep}{2pt}
\caption{Repeatability and reasoning tokens of each judge. IPR's two calls agree most often, and IPR reasons least. Top rows: 604 SFT programs scored twice; within group: each group's mean subtracted first. Best program: top score in the group, fixed tie order; a random pick matches in 29\% of groups. Last row: 1,050 earlier-SFT programs, one call each. Bold: most repeatable.}
\begin{tabular*}{\columnwidth}{@{\extracolsep{\fill}}lccc@{}}
\toprule
Measure & IR & PR & IPR \\
\midrule
Pearson, within group & 0.78 & 0.73 & \textbf{0.86} \\
Mean abs.\ change (points) & 2.96 & 2.63 & \textbf{2.54} \\
Same score twice (\%) & \textbf{21} & 17 & \textbf{21} \\
Same best program (\%) & \vii{53}{[46, 61]} & \vii{56}{[48, 63]} & \vii{\textbf{58}}{[50, 65]} \\
\midrule
Tokens above IPR & \vii{$+$8.7}{[6.5, 10.9]} & \vii{$+$29.4}{[26.6, 32.3]} & \blank \\
\bottomrule
\end{tabular*}
\label{tab:supp-repeat}
\end{table}

\noindent\textbf{Less stable scores come with longer reasoning.}
The Spearman correlation between a program's score spread across calls (largest minus smallest) and its mean reasoning tokens is clearly positive for every judge and set, 0.28 to 0.38 (604 SFT programs, two calls; 1,050 earlier-model programs, three IPR calls). This suggests the judge reasons longer when it is less certain.

\section{Model size}
\label{sec:supp-scaling}

GenEval2 AM rises with model size at every stage, and training narrows the gap between sizes (\cref{fig:scaling}). SFT and GRPO with IPR use the main setup.

\begin{table}[!htb]
\centering\footnotesize
\setlength{\tabcolsep}{3pt}
\setlength{\tabcolsep}{5pt}
\caption{GenEval2 AM by model size and training stage. Training narrows the gap between model sizes. 800 prompts, failed renders score 0 (solid lines of \cref{fig:scaling}).}
\begin{tabular}{@{}lrrr@{}}
\toprule
 & \multicolumn{3}{c@{}}{GenEval2 AM (0--100)} \\
\cmidrule(l){2-4}
Model & Base & + SFT & + GRPO\textsubscript{IPR} \\
\midrule
Qwen3.5-0.8B & 0.4 & 22.2 & 26.9 \\
Qwen3.5-2B   & 1.3 & 33.2 & 50.7 \\
Qwen3.5-4B   & 6.9 & 55.3 & 67.3 \\
Qwen3.5-9B   & 6.2 & 57.5 & 69.7 \\
Qwen3.8-27B  & 60.2 & 73.4 & 77.4 \\
\bottomrule
\end{tabular}
\label{tab:supp-scaling}
\end{table}

\noindent\textbf{Results.}
Between 4B and 27B the gap is 53.3 AM for base models and 10.1 after GRPO (\cref{tab:supp-scaling}). GRPO adds to SFT at every size, from 4.0 points at 27B to 17.5 at 2B.

\noindent\textbf{Failed renders.}
After training almost every prompt renders, so AM over all prompts nears AM over rendered prompts (\cref{tab:supp-scaling-valid}; dashed lines in \cref{fig:scaling}).

\begin{table}[!htb]
\centering\footnotesize
\setlength{\tabcolsep}{3pt}
\caption{Render rate and GenEval2 scores of the 9B and 27B models. After training almost every prompt renders. GM and AM: 800 prompts, failed renders score 0. Valid: \% of prompts that yield an image. Rendered AM: AM over those prompts.}
\begin{tabular}{@{}llrrrr@{}}
\toprule
Size & Stage & GM & AM & Valid (\%) & Rendered AM \\
\midrule
9B & Base & 1.2 & 6.2 & 25.5 & 24.4 \\
   & + SFT & 26.4 & 57.5 & 92.9 & 61.9 \\
   & + GRPO\textsubscript{IPR} & 38.4 & 69.7 & 97.3 & 71.7 \\
\midrule
27B & Base & 31.5 & 60.2 & 88.0 & 68.4 \\
    & + SFT & 43.9 & 73.4 & 98.5 & 74.6 \\
    & + GRPO\textsubscript{IPR} & 49.5 & 77.4 & 98.4 & 78.7 \\
\bottomrule
\end{tabular}
\label{tab:supp-scaling-valid}
\end{table}

\section{Other reward judges}\label{sec:supp-judges}

IPR improves on SFT with every judge we test, and the strongest judge trains the best model (\cref{tab:judge-reward}). So the reward does not depend on one strong closed judge.

\noindent\textbf{Setup.}
We run GRPO with IPR from the same Qwen3.5-9B SFT model and change only the reward judge: GPT-6.1 Sol (our default), GPT-6 Luna, or Qwen3.8-27B with thinking.

\section{Prompts}\label{sec:supp-prompts}

These are the prompts of \cref{sec:experiments} and the cleaning of \cref{sec:stage2}.

\noindent\textbf{Model instruction.}
SFT, GRPO and evaluation use this system message; the user message is the text prompt.
\promptbox{Write JavaScript that renders the described image as realistically as possible. Define \textasciigrave{}async function render(stage)\textasciigrave{} where \textasciigrave{}stage\textasciigrave{} is an empty 512x512 DOM element already on the page - build whatever you need inside it. Do not call any AI image-generation or text-to-image service. Reply with only the code, no explanation.}

\noindent\textbf{Teacher instruction.}
GPT-5.6 Luna, Terra and Sol get the same two messages at medium effort, at most 32,000 completion tokens, no image, tools or corrections.

\noindent\textbf{Judge prompts.}
Each call asks for a single integer from 0 to 100; a reply that is not one is retried up to three times.

\noindent\emph{PR (program only).} System message:
\promptbox{You will be shown a text prompt and a JavaScript program. When executed, the program draws an image on a 512x512 canvas. Without running it, judge whether the image the program draws would match the prompt.}
\noindent User message (\texttt{\{program\}}: the cleaned program):
\promptbox{Prompt: \{prompt\}\par
\vspace{0.6\baselineskip}Program:\par
\textasciigrave{}\textasciigrave{}\textasciigrave{}javascript\par
\{program\}\par
\textasciigrave{}\textasciigrave{}\textasciigrave{}\par
\vspace{0.6\baselineskip}Score harshly, like a strict critic. Most programs have visible problems, so most should score well below 50; reserve scores above 80 for programs whose image would match the prompt almost perfectly. How well does the image drawn by this program match the prompt? Answer with a single integer from 0 (not at all) to 100 (perfectly), and nothing else.}

\noindent\emph{IPR (image and program, one call).} System message:
\promptbox{You will be shown a text prompt, a JavaScript program and the 512x512 image it drew when executed. Judge whether the image matches the prompt. Use the code to identify what each shape is meant to be, but score what is actually visible in the image.}
\noindent User message: the text below, the rendered PNG at high detail, and the question.
\promptbox{Prompt: \{prompt\}\par
\vspace{0.6\baselineskip}Program:\par
\textasciigrave{}\textasciigrave{}\textasciigrave{}javascript\par
\{program\}\par
\textasciigrave{}\textasciigrave{}\textasciigrave{}\par
\vspace{0.6\baselineskip}[image]\par
\vspace{0.6\baselineskip}Score harshly, like a strict critic. Most programs have visible problems, so most should score well below 50; reserve scores above 80 for programs whose image would match the prompt almost perfectly. How well does the image match the prompt? Answer with a single integer from 0 (not at all) to 100 (perfectly), and nothing else.}

\noindent\emph{IR (image only).} System message:
\promptbox{You will be shown a text prompt and a 512x512 image. Judge whether the image matches the prompt. Score what is actually visible in the image.}
\noindent User message: prompt, PNG at high detail, question.
\promptbox{Prompt: \{prompt\}\par
\vspace{0.6\baselineskip}[image]\par
\vspace{0.6\baselineskip}Score harshly, like a strict critic. Most images have visible problems, so most should score well below 50; reserve scores above 80 for images that match the prompt almost perfectly. How well does the image match the prompt? Answer with a single integer from 0 (not at all) to 100 (perfectly), and nothing else.}

\noindent\emph{avgR (two calls).} Reward $(s_\text{PR} + s_\text{IR}) / 2 / 10$ from the PR and IR calls above, run in parallel.

\noindent\textbf{Cleaning the program.}
PR, IPR and the PR call of avgR read a cleaned program: a JavaScript parser removes every comment (keeping strings, regular expressions and template literals), then terser removes unused variables, functions, strings and dead code, keeping names and \texttt{render}. If either step fails, only comments are removed. The image is always rendered from the original program.

\noindent\textbf{Example training prompts.}
The first three of the 1,000 Stage~2 prompts of each style:

\noindent\emph{GenEval2 grammar.}
\promptbox{a checkered broccoli behind seven pandas, and a giraffe\par
five metal turtles on a airplane behind three hamsters\par
a wooden clock, and a bed to the right of four croissants}

\noindent\emph{FLUX-Reason-6M captions.}
\promptbox{A cozy bedroom setup featuring a Llbean bed adorned with a red and black buffalo plaid flannel comforter cover, complemented by white pillows and a rustic wooden sign reading "MOOSEHEAD LAKE" on the wall.\par
\vspace{0.6\baselineskip}An inverted mountainous island emerges from the ocean, its jagged peaks piercing the surface while its mirrored silhouette extends deep into the depths below, defying gravity and creating a surreal reflection of land and sea.\par
\vspace{0.6\baselineskip}A green Ford Cortina model car sits atop its vintage Matchbox packaging, featuring a blue and yellow box with the "MATCHBOX" logo prominently displayed and an illustration of a blue Ford Cortina below.}

\section{Training details}\label{sec:supp-training}

All settings of the main setup are in \cref{tab:supp-settings}, which extends \cref{tab:settings} and the datasets paragraph of \cref{sec:experiments}.

\begin{table}[!htb]
\centering\footnotesize
\setlength{\tabcolsep}{3pt}
\caption{Training settings of the main setup, for all rewards.}
\begin{tabular}{@{}>{\raggedright\arraybackslash}p{0.28\columnwidth}>{\raggedright\arraybackslash}p{0.30\columnwidth}>{\raggedright\arraybackslash}p{0.36\columnwidth}@{}}
\toprule
Setting & SFT & GRPO \\
\midrule
\multicolumn{3}{@{}l}{\grp{Data}} \\
Training data & 35K prompt--program pairs & 2K prompts \\
Passes over the data & 2 & 1 \\
Max.\ sequence & 8,192 tokens (prompt and program) & 8,192 program tokens \\
\midrule
\multicolumn{3}{@{}l}{\grp{Optimisation}} \\
Updates & 2,200 & 250 \\
Batch per update & 32 sequences & 8 prompts $\times$ 8 programs \\
Optimiser & AdamW, $\beta$ 0.9 / 0.999, $\epsilon$ $10^{-8}$ & AdamW, $\beta$ 0.9 / 0.999 \\
Weight decay & 0 & 0 \\
Gradient-norm clipping & 1.0 & 0.02 \\
Peak learning rate & $1.4{\times}10^{-4}$ & $2{\times}10^{-5}$ \\
Warm-up & 30 updates & none \\
Schedule & linear, to 0 at update 2,400; stopped at 2,200 ($\approx 1.2{\times}10^{-5}$) & linear, to 0 at update 250 \\
Precision & bf16 & fp16 \\
Seed & 42 & 42 \\
\midrule
\multicolumn{3}{@{}l}{\grp{LoRA}} \\
Rank / $\alpha$ & 64 / 32 & 64 / 32, new adapter on the merged SFT model \\
Dropout & 0.05 & 0 \\
Target matrices & \multicolumn{2}{>{\raggedright\arraybackslash}p{0.66\columnwidth}@{}}{q, k, v, o projections of full attention; output projection of linear attention; gate, up, down projections of the MLP} \\
\midrule
\multicolumn{3}{@{}l}{\grp{Loss}} \\
Objective & cross-entropy on program tokens and end token & GRPO clipped objective, token-level mean over the batch \\
Clipping range $\epsilon$ & \blank & 0.2 \\
KL coefficient & \blank & 0.02, k3 estimate against the SFT model \\
Advantage & \blank & score $-$ group mean, not divided by std \\
Gradient steps per batch & \blank & 1 \\
Sampler correction & \blank & truncated token-level importance weight \\
\midrule
\multicolumn{3}{@{}l}{\grp{Sampling}} \\
Sampling in training & \blank & temperature 1, top-$p$ 0.95, top-$k$ 20 \\
Evaluation & \multicolumn{2}{>{\raggedright\arraybackslash}p{0.66\columnwidth}@{}}{temperature 1, top-$p$ 0.95, top-$k$ 20, one program per prompt, fixed seed per prompt} \\
Thinking mode & off & off \\
\midrule
\multicolumn{3}{@{}l}{\grp{Rendering and reward}} \\
Render timeout & \multicolumn{2}{l@{}}{60\,s} \\
Blank image & \multicolumn{2}{>{\raggedright\arraybackslash}p{0.66\columnwidth}@{}}{pixel standard deviation below 1 (0--255 scale)} \\
Judge & \blank & GPT-6.1 Sol, medium effort \\
Judge calls & \blank & 1 per program (avgR: 2) \\
Reward & \blank & judge score / 10, in [0, 10] \\
Failed render & \blank & $-$1, not judged \\
\bottomrule
\end{tabular}
\label{tab:supp-settings}
\end{table}

\noindent\textbf{SFT.}
Each example is the system message of \cref{sec:supp-prompts}, the prompt (masked in the loss) and the teacher program. No example exceeds 8,192 tokens. The final checkpoint is merged into the base weights in fp16 to start GRPO.

\noindent\textbf{GRPO.}
Each of the 2,000 prompts is used once. A separate inference server samples from a copy of the model updated before every batch; each token's loss is weighted by the truncated ratio of trainer to server probabilities. A program cut off at 8,192 tokens is rendered as is.

\noindent\textbf{Rendering.}
The blank test takes each colour channel's standard deviation over the image, then the root mean square over the three channels.

\noindent\textbf{Evaluation.}
Evaluation allows 12,000 tokens. On the 1,500 GenEval2 and PRISM-Bench prompts, 70 base, 36 SFT and at most 6 programs of each GRPO model pass 8,192 tokens; only the base model reaches 12,000 (8 prompts).

\end{document}